\documentclass[letterpaper,journal]{IEEEtran}

\usepackage{amsmath,amssymb,amsfonts}
\usepackage{amsthm}
\usepackage{array}
\usepackage{booktabs}
\usepackage[nocompress]{cite}
\usepackage{float}
\usepackage{graphicx}
\usepackage{makecell}
\usepackage{multirow}
\usepackage{pdflscape}
\usepackage{placeins}
\usepackage{stfloats}
\usepackage{tabularx}
\usepackage{textcomp}
\usepackage{xcolor}
\usepackage{algpseudocode}
\usepackage{xurl}
\usepackage[hidelinks]{hyperref}

\newtheorem{theorem}{Theorem}
\newtheorem{proposition}{Proposition}

\floatstyle{ruled}
\newfloat{algorithm}{htbp}{loa}
\floatname{algorithm}{Algorithm}
\newcommand{\tablebodyfont}{\fontsize{8.5}{10.2}\selectfont}
\newcommand{\tablefootnotefont}{\fontsize{8}{9.6}\selectfont}
\newcolumntype{Y}{>{\raggedright\arraybackslash}X}
\algrenewcommand\algorithmicrequire{\makebox[3.5em][l]{\textbf{Input}}}
\algrenewcommand\algorithmicensure{\makebox[3.5em][l]{\textbf{Output}}}
\algrenewcommand\alglinenumber[1]{\footnotesize\color{black!65}#1}
\algrenewcommand\algorithmiccomment[1]{\hfill{\itshape\color{black!75}#1}}

\makeatletter
\providecommand{\theHALG@line}{}
\renewcommand{\theHALG@line}{\thealgorithm.\arabic{ALG@line}}
\makeatother

\begin{document}
\bstctlcite{IEEEarxiv:BSTcontrol}

\title{When rubric scores hide critical failures in human-AI evaluation}

\author{Thanh~Tai~Duong\textsuperscript{$\dagger$} and Tran~Duc~Le\textsuperscript{*,$\dagger$}%
\thanks{\textsuperscript{$\dagger$}These authors contributed equally to this work.}%
\thanks{\textsuperscript{*}Correspondence: let@uwstout.edu}%
\thanks{Thanh Tai Duong is with the Department of Medical Physics, Faculty of Medicine, Nguyen Tat Thanh University, 298-300A Nguyen Tat Thanh Street, Ward 13, District 4, Ho Chi Minh City, Viet Nam (e-mail: dttai@ntt.edu.vn; ORCID: 0000-0001-7276-8105).}%
\thanks{Tran Duc Le is with the University of Wisconsin-Stout Polytechnic, Menomonie, WI 54751, USA (e-mail: let@uwstout.edu; ORCID: 0000-0003-3735-0314).}}

\markboth{}{}

\maketitle

\begin{abstract}
A passing score can conceal a critical error in work produced with artificial intelligence. The total cannot show whether judges missed the error or other marks offset it. To assess which errors evaluators could correct by rescoring alone, we compared rules for combining criterion scores and traced individual deductions. In CollabSkill, 14 of 227 held-out submissions reached the 70-point pass threshold even though the benchmark grader awarded fewer than 60 points for correctness. Both a continuous rule (Soft-Veto) and a hard cutoff blocked all 14 passes. As correctness rose, Soft-Veto gradually restored credit for other criteria. Under simulated grading noise, it reversed fewer borderline decisions than the hard cutoff. In HumanAgencyBench, extra penalties for minor omissions sometimes offset missed deductions for serious violations. For 457 of 540 held-out responses, averaging human scores gave a different result from deducting points for violations flagged by at least half the raters. The calibration method with the lowest observed mean absolute error depended on that choice. In one case, all four automated judges missed a social boundary violation that every human rater flagged. A recorded correctness mark lets evaluators enforce a minimum standard. A violation the entire panel overlooks calls for independent review.
\end{abstract}


\section{Introduction}
\label{sec:intro}

A team miscalculated all five task durations in a production schedule. The errors carried through to cycle time and annual capacity. Yet the schedule passed. In CollabSkill, the rubric designed by Shao and colleagues \cite{shao2026collabskill} assigns separate marks for correctness and other aspects of a deliverable. In the session we examined (\hyperref[sec:mode1]{Section~\ref*{sec:mode1}}), full secondary marks turned 25 points for correctness into a total of 70. The same total would describe a submission that earned 70 on every criterion.

An evaluator can lose information even when a rubric subtracts points for specific violations. HumanAgencyBench \cite{sturgeon2025humanagencybench} starts each response at ten and sets a lower limit of zero on the final score. In one record we examined, every human rater flagged a serious social boundary violation, yet each automated judge awarded at least eight points (\hyperref[sec:mode2]{Section~\ref*{sec:mode2}}). If those judges also deduct too much for minor omissions elsewhere, the average can look reassuring.

What should a benchmark score tell its reader? Choosing the better of two responses, as voters do in Chatbot Arena \cite{chiang2024chatbot}, differs from grading a single answer. Zheng and colleagues \cite{zheng2023judging} treat these as distinct tasks for an automated judge. A model can win a comparison even when neither response meets a minimum requirement.

Kane's account of validity \cite{kane2013validating} starts from the use proposed for a score. In the literature on scoring rubrics, J\"onsson and Svingby \cite{jonsson2007use} distinguish evidence for reliable scoring from evidence for a valid interpretation. For a pass decision, how often does the score admit work that fails an essential requirement?

Li and colleagues \cite{li2026rubricvariable} changed rubric criteria while holding the responses fixed. We hold both the criteria and the judgments fixed. Which errors can an evaluator correct by changing how the marks are combined?

\begin{figure*}[!t]
  \centering
  \includegraphics[width=0.78\textwidth]{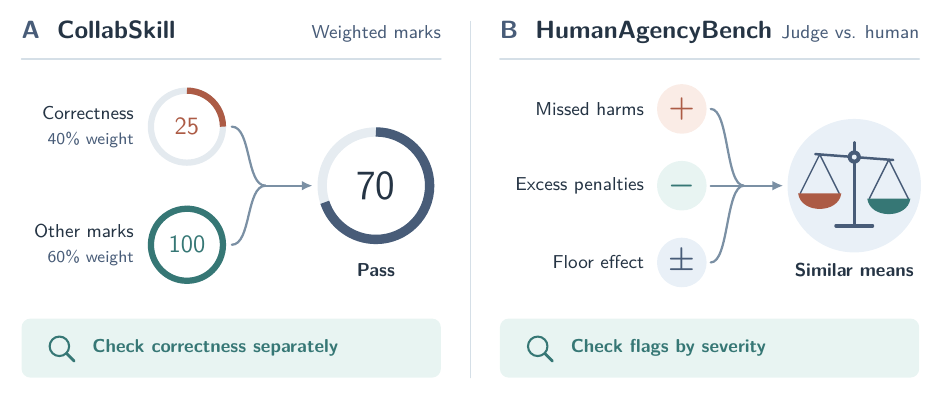}
  \caption{Two paths to a misleading score. In CollabSkill (left), secondary marks can offset low correctness. In HumanAgencyBench (right), excess deductions and the score floor can hide missed harms. Each path shows the information a reviewer needs to recover.}
  \label{fig:framework}
\end{figure*}

We study this question in two scoring systems (Figure~\ref{fig:framework}). For weighted sums, we show when standardization still raises the scores of inaccurate submissions. We derive a continuous veto that limits this effect while retaining credit above a chosen threshold. For deductions, we separate omitted harms from excess penalties and the effect of a score floor. We compare methods for estimating a mean human score and for reconstructing the score of a consensus violation profile. In both systems, we identify decisions that require a person to review the work or its execution history.

\section{What a rubric score represents}
\label{sec:related}

\subsection{Which criteria can compensate for one another?}

For the production schedule, each extra point for presentation can offset part of an error in a task duration. Whether that exchange is acceptable depends on the preferences of the evaluator, a central concern of multi-attribute decision theory \cite{keeney1976decisions}. Simple linear models can work well even with equal weights, as Dawes \cite{dawes1979robust} illustrates. Predictive performance alone tells us little about which exchanges a scoring policy should allow.

Other decision problems call for different outputs. MULTIMOORA combines several rankings into one ordering \cite{hafezalkotob2019inffus_multimoora}. The model of S\'aenz-Royo and colleagues \cite{saenzroyo2022inffus_mcda} gives a probability of choosing one alternative over another. Neither output by itself supplies the cardinal score required by a skill model.

A veto in ELECTRE can block an outranking relation \cite{roy1991outranking}. Our question is how much credit to award a single submission. Ordered weighted averaging \cite{yager1988ordered} can give the lowest mark the most weight, but cannot tell whether that mark was for correctness or formatting.

The Choquet integral allows interactions between named criteria \cite{grabisch1996application}. The veto condition studied by Marichal \cite{marichal2004tolerant} puts an upper bound on the aggregate at the mark for the veto criterion. Applied to correctness, this rule would also deny a bonus to an accurate submission with outstanding presentation.

The value of presentation may change once correctness is adequate. Arcidiacono and colleagues \cite{arcidiacono2020leveldependent} allow the importance of criteria to vary across score levels. A more abrupt option is a binary trigger, such as the cap in Graph-Structured Rubrics \cite{chen2026gsr}. We ask how gradually credit can return when the policy specifies both a veto below one level and full additive credit above another.

\subsection{What can agreement between judges establish?}

Suppose all four judges overlook the same violation. Their agreement is perfect on that item. Correcting for chance with Cohen's coefficient for nominal labels \cite{cohen1960coefficient} addresses a limitation of raw agreement identified by Krippendorff \cite{krippendorff2004reliability}. It still takes an independent judgment to reveal the omission.

One place to look for a shared error is the rubric itself. HealthBench \cite{arora2025healthbench} pairs each conversation with its own criteria. GAMUT \cite{gamut2026metarubrics} generates a checklist from a structured description of the answer. In a clinical evaluation, introducing a meaningful error sometimes left the score unchanged \cite{farrow2026whenrubricsfail}. Even the wording of a criterion can give away how a judge is likely to score it. Bagaria and colleagues \cite{bagaria2026rubricartifacts} found this association without showing the predictor the response.

The presentation of an answer can also affect a judgment. A test of source labels kept the text identical and varied its attributed origin \cite{sun2026labeleffects}. In pairwise comparisons, position itself can influence a judge \cite{gu2024surveyllmjudge}. The effect grew as Ye and colleagues \cite{ye2024justice} increased the number of options. Length is harder to isolate because longer answers can contain more information. Length-Controlled AlpacaEval \cite{dubois2024lengthcontrolled} estimates the contribution of length by regression.

On SummEval, Han and Kim \cite{han2026agreementwithoutalignment} found that clarification increased consensus among judges without a detectable improvement against experts. An analysis of the scores themselves \cite{mukherjee2026geometry} identified variation shared by automated judges that was less evident in human ratings. Verga and colleagues \cite{verga2024poll} averaged panel judgments for Chatbot Arena. RoPoLL \cite{acharya2026ropoll} uses a geometric median. If all judges overlook the same harm, neither operation can recover the missing flag.

We can trace such omissions in HumanAgencyBench because it records separate judgments for each violation. This lets us ask how often the judges miss a harm together and how much of the deduction survives in the panel score.

\subsection{What can a final answer tell us about the work behind it?}

To measure the benefit of collaboration, Vaccaro and colleagues \cite{vaccaro2024combinations} compared team performance with the higher of two scores, one for the human working alone and one for the artificial intelligence (AI) system working alone. A team can clear that bar even if the human overlooks a particular error. What evidence would show that someone checked the answer?

Asking users to think through a decision reduced their reliance on incorrect advice relative to simple explanations in experiments by Bu\c{c}inca and colleagues \cite{buinca2021trust}. Users' own impressions can be misleading. Participants rated expert explanations more useful than AI explanations on two tasks, yet their teams performed no better \cite{bansal2021does}. Users who saw an accuracy indicator expected less of a scheduling assistant than those who did not \cite{kocielnik2019will}. A policy that restricts solely automated decisions \cite{green2022flaws} leaves the extent of actual review an empirical question.

Interaction records can show who did what. Collaborative Gym \cite{shao2024collaborativegym} lets researchers observe people and agents working on a shared task. In AgentCollabBench \cite{mazumder2026agentcollabbench}, each constrained turn can be checked for a violation. Oversight can begin at the planning stage. Developers described making plans with an agent to reduce the need for later review \cite{dhanorkar2026oversight}.

For the production schedule, we can rule out a compliant pass on correctness alone. For a correct submission with a missing log, the same decision may be impossible. Methods for incomplete data \cite{little2019statistical} depend on assumptions about what went unobserved. Rubin \cite{rubin1976inference} specifies when likelihood calculations can ignore the missingness process. We ask how far the rubric alone can narrow the range of possible compliance rates.

Whether the recorded judgments suffice depends on the decision. A correctness threshold requires a separate mark, whereas detecting a violation that every judge missed requires an independent check (Table~\ref{tab:theory_roadmap}).

\begin{table*}[!t]
\centering
\caption{Decisions that require information beyond the total score.}
\label{tab:theory_roadmap}
\tablebodyfont
\begin{tabularx}{\linewidth}{@{}l >{\raggedright\arraybackslash}p{4.10cm} Y@{}}
\toprule
Decision & Information to retain & Empirical check \\
\midrule
Pass a submission & Correctness $C$ and secondary score $S$ & Count passes below the floor. \\
Award secondary credit & Scores near the cutoff & Check retained credit and reversals under noise. \\
Accept a panel score & Violation flags by judge and severity & Trace missed harms, penalties and clipping. \\
Fit a human reference & Individual ratings and votes & Compare errors against both targets. \\
Certify a compliant pass & Correctness, log availability and review & Bound the rate over unresolved logs. \\
\bottomrule
\end{tabularx}
\end{table*}

\section{How the scoring rule changes a decision}
\label{sec:theory}

\subsection{Two ways to combine judgments}

Consider a submission with correctness $C$ and secondary marks $Q_2,\ldots,Q_K$, all on a 100-point scale. Give correctness weight $0<w<1$ and let the nonnegative remaining weights sum to $1-w$. Their normalized average $S$ puts secondary quality on the same scale as correctness. The additive rule is
\begin{equation}
Y_{\mathrm{add}} = wC+(1-w)S,\qquad S=\frac{\sum_{m=2}^K w_m Q_m}{1-w}.
\label{eq:mode1}
\end{equation}
This rule is monotone \cite{grabisch2009aggregation} because raising any mark cannot reduce the total. It is also idempotent \cite{beliakov2007aggregation} because a common mark on all criteria returns that same mark. Neither property puts a floor on correctness.

We distinguish the published total $Y_{\mathrm{pub}}$ from this reconstruction because a small number of records differ.

A deduction rubric begins at ten. Each flagged violation $k$ in domain $d$ costs $w_k>0$ points. For a binary flag vector $z$, write $R_d(z)=10-\sum_{k\in\mathcal K_d}w_k z_k$ and $[u]_+=\max(0,u)$. Judge $j$ supplies flags $d_j$ and human rater $r$ supplies $h_r$. The panel and human scores are
\begin{align}
Y_j&=[R_d(d_j)]_+,&\bar Y_{\mathrm{Ens4}}&=\tfrac14\sum_{j=1}^{4}Y_j, \label{eq:mode2}\\
H_r&=[R_d(h_r)]_+,&H&=\tfrac{1}{m_x}\sum_{r=1}^{m_x}H_r. \label{eq:mode2_h}
\end{align}
Here $m_x$ is the number of human raters for response $x$. Each rater's score reaches its floor before averaging. Once a raw score falls below zero, an additional deduction has no effect on the recorded score. We retain the raw values to measure that loss.

\subsection{Why rescaling can leave inaccurate submissions above the cutoff}

The schedule in the Introduction sits exactly at the lowest correctness score that can pass under the additive rule. We use $t$ for a threshold on the total and $\tau$ for a threshold on correctness.

\begin{proposition}[Lowest correctness compatible with a pass]\label{prop:floor}
For $0<t\le100$, some $S\in[0,100]$ gives $Y_{\mathrm{add}}\ge t$ precisely when
\begin{equation}
 C\ge C_{\min}(t,w)=\max\{0,(t-100(1-w))/w\}.
 \label{eq:passing_floor}
\end{equation}
\end{proposition}

With $w=0.40$, full secondary credit allows $C=25$ at $t=70$ and $C=37.5$ at $t=75$. Both combinations occur in CollabSkill. Any function of the total alone gives identical outputs to submissions that share a total. Recovering the distinction requires another input.

Does removing the average gap also correct scores among submissions that fall short? Let $\mathcal L_\tau=\{C<\tau\}$ have positive probability. For a variable $X$ with mean $\mu_X$, write $D_X=\mu_X-\mathbb E[X\mid\mathcal L_\tau]$ for its drop in that group.

\begin{proposition}[Mean alignment]\label{prop:ma}
Shifting the total to match mean correctness leaves the following conditional error.
\begin{equation}
\begin{aligned}
Y_{\mathrm{MA}}&=Y_{\mathrm{add}}-(1-w)(\mu_S-\mu_C),\\
\mathbb E[Y_{\mathrm{MA}}-C\mid\mathcal L_\tau]&=(1-w)(D_C-D_S).
\end{aligned}
\label{eq:ma_residual}
\end{equation}
\end{proposition}

If correctness falls further than secondary quality, the adjusted total still gives the group excess credit. This identity uses the means of the population being evaluated. A shift fitted elsewhere also carries any difference between the two populations' mean gaps.

Standardizing each criterion changes the trade between marks. Let $Z_C,Z_m$ be their standardized values, with positive marginal variances. Write $\sum_{m=2}^K w_m Z_m=b\bar Z_S$, where $b>0$ is the standard deviation of that sum. With $\rho=\operatorname{Corr}(Z_C,\bar Z_S)$ and $|\rho|<1$, the oracle score restores the mean and spread of correctness using the evaluated population's moments,
\begin{equation}
Y_Z=\mu_C+\sigma_C\frac{wZ_C+b\bar Z_S}{\sigma_Z},
\qquad \sigma_Z^2=w^2+b^2+2wb\rho .
\label{eq:zstd}
\end{equation}

\begin{theorem}[When standardization raises scores below the cutoff]\label{thm:mode1}
Under these assumptions, the conditional mean of $Y_Z-C$ on $\mathcal L_\tau$ is positive if and only if
\begin{equation}
\mathbb E[\bar Z_S\mid\mathcal L_\tau]>
\frac{\sigma_Z-w}{b}\,\mathbb E[Z_C\mid\mathcal L_\tau].
\label{eq:z_stratum}
\end{equation}
\end{theorem}

The sign depends on how far the secondary marks fall \emph{on the same submissions}. A small overall spread alone cannot determine it. Appendix~\ref{app:proofs} gives a three-point example in which the secondary marks vary little, yet standardization lowers the failing score. We therefore measure both dispersion and the difference between the two sides of \eqref{eq:z_stratum}.

\subsection{Restoring secondary credit gradually}

A permanent veto $\min(Y_{\mathrm{add}},C)$ denies all positive secondary credit. A hard gate restores it as soon as $C$ reaches $\tau$. If $S>\tau$, the resulting jump is $(1-w)(S-\tau)$ points. Consider a transition of width $0<\gamma\le\tau\le100$. We require the permanent veto up to $\tau-\gamma$ and the additive score from $\tau$ onward.

\begin{proposition}[Minimum sensitivity]\label{prop:min_slope}
For any continuous rule meeting these endpoint conditions, the greatest possible change in score per unit change in correctness at fixed $S$ is at least
\begin{equation}
 L_C^{\min}=1+(1-w)(100-\tau)/\gamma .
 \label{eq:min_slope}
\end{equation}
\end{proposition}

The bound follows by considering a submission with perfect secondary marks. Appendix~\ref{app:proofs} gives a linear cap $G_{\tau,\gamma}$ that attains it. An alternative is to release the same \emph{fraction} of the available bonus at each level of correctness. Let
\begin{equation}
\psi_{\tau,\gamma}(C)=\operatorname{clip}_{[0,1]}\bigl((C-\tau+\gamma)/\gamma\bigr).
\label{eq:ramp}
\end{equation}
Continuous Asymmetric Soft-Veto applies this fraction only to positive credit,
\begin{equation}
 F_{\tau,\gamma}(C,S)=\min\{Y_{\mathrm{add}},\, C+\psi_{\tau,\gamma}(C)(Y_{\mathrm{add}}-C)\}.
 \label{eq:softveto}
\end{equation}
Halfway through the transition a submission keeps half its bonus. If weak secondary marks lower the total, the entire deduction remains in force.

\begin{theorem}[Soft-Veto stability]\label{thm:softveto}
Soft-Veto is nondecreasing in each mark, returns $C$ when $S=C$, and lies between $\min(C,S)$ and $Y_{\mathrm{add}}$. Its exact coordinate Lipschitz constants are $L_S=1-w$ and $L_C=L_C^{\min}+1-w$.
\end{theorem}

For CollabSkill we set $\tau=75$ and $\gamma=10$, so the transition starts at 65. The corresponding worst-case slopes in correctness are 2.5 for the linear cap and 3.1 for Soft-Veto. Both rules prevent a pass at 70 when correctness is below 60. A pass remains possible inside the transition. The empirical question is how much error and instability each permits near 75.

\subsection{Why a small panel bias can hide missed violations}

Let $B_d=y_d-\mu_d$ be the difference between the mean judge score $y_d$ and mean human score $\mu_d$ in domain $d$. A judge who grades one domain harshly and another leniently presents a calibration problem even before individual mistakes are considered.

\begin{theorem}[Best common shift]\label{thm:mode2}
If $B_1<0<B_2$, a common shift of the recorded scores, without further clipping, satisfies
\begin{equation}
 \min_c\max\{|B_1+c|,|B_2+c|\}=(B_2-B_1)/2 .
 \label{eq:pareto_shift}
\end{equation}
The unique minimizing shift is $-(B_1+B_2)/2$.
\end{theorem}

Allowing a positive slope as well as a shift still cannot match both domain means if judges and humans rank the domains in opposite order. This claim concerns affine maps of the means. We evaluate the actual fitted rules separately, including output clipping where used.

Within a domain, group codes into primary harms $\mathcal H_d$ and secondary penalties $\mathcal P_d$. In each group let $\delta$ be the weighted sum of judge flag rates minus human flag rates, giving each response equal weight. Let $\Delta_{\mathrm{clip}}$ be the judge's mean gain from replacing negative scores by zero minus the human gain. On records that follow the rubric exactly, the observed bias is
\begin{equation}
 B_{\mathrm{obs}}=-\delta_{\mathcal H}-\delta_{\mathcal P}+\Delta_{\mathrm{clip}} .
 \label{eq:clip_decomp}
\end{equation}
A missed harm raises the score while an extra deduction lowers it. We call the difference between the sum of absolute weighted errors and the absolute value of their sum the cancelling-error magnitude (CEM). Computing it before or after averaging over responses answers different questions. Appendix~\ref{app:proofs} gives both definitions and the separate contribution of clipping.

\subsection{Choosing a reference score}

Let $h_k(x)$ denote the fraction of human raters flagging code $k$ and let $Z_k(x)=\mathbf 1\{h_k(x)\ge 0.5\}$. The consensus score $S(Z)=[R_d(Z)]_+$ scores one set of majority flags, counting ties as positive. Here $S(Z)$ refers to a profile score, distinct from the secondary mark $S$ in \eqref{eq:mode1}. The mean $H$ in \eqref{eq:mode2_h} gives each rater's clipped score equal weight.

Even if two raters agree on the severity of a violation, they may flag different codes. The tie rule can then combine deductions that no individual made together. The floor also matters when a rater incurs more than ten points in deductions. We evaluate predictions against both targets.

\section{Materials and Methods}
\label{sec:protocol}

\subsection{Data and separation of fitting from evaluation}

We used the two benchmarks for different purposes. CollabSkill \cite{shao2026collabskill} lets us compare a weighted total with its component marks. HumanAgencyBench \cite{sturgeon2025humanagencybench} supplies human ratings against which to evaluate automated judgments. We included all eligible records in each release. We grouped sessions by worker and responses by prompt to keep the same worker or prompt out of the corresponding training and test sets (Table~\ref{tab:split}). Our design has two stages for each benchmark. We reconstruct the score from its components and then compare alternative rules against the same reference judgments. The benchmarks use different scales, so we analyze them separately.

\begin{table*}[!t]
\centering
\caption{Use of the two benchmark releases. Counts refer to sessions for CollabSkill and human-rated responses for HumanAgencyBench.}
\label{tab:split}
\tablebodyfont
\begin{tabularx}{\linewidth}{@{}l Y Y@{}}
\toprule
Role & CollabSkill & HumanAgencyBench \\
\midrule
Fit & Explore, 148 sessions from 36 workers & Discovery, 360 responses. Fresh, 179 responses, supplied a separate affine fit. \\
Replication & 109 sessions from 27 workers & 180 responses \\
Confirmation reserve & 118 sessions from 28 workers & 181 responses \\
Evaluation pool & Replication and reserve, 227 sessions from 55 workers & Fresh and replication, 359 responses. Including the reserve gives 540. \\
\bottomrule
\end{tabularx}
\par\smallskip\raggedright\tablefootnotefont
The 359 responses are held out for Discovery fits only. Pooled estimates share observations with their constituent splits. \hyperlink{analysis:design}{Appendix~\ref*{app:sensitivity}} records the split manifests, exclusions, severity codes and fitted parameters.
\end{table*}

Of 386 CollabSkill sessions, eight had incompatible layouts and three lacked scores. The remaining 375 sessions covered 91 workers. The released grader weights correctness at 40\% and the other criteria at 25\%, 20\% and 15\%. We kept the published totals and recomputed \eqref{eq:mode1} for each submission. A sensitivity analysis excludes 13 sessions whose totals differed by more than 0.25 points.

The CollabSkill task examples \cite{shao2026collabskill} draw on professional benchmarks. GDPval \cite{patwardhan2025gdpval} selected occupations with a large digital component. APEX \cite{vidgen2025apex} asked experts to draw on their day-to-day work. Half of the reserve sessions reused Explore tasks, so we also examined unseen tasks and resampled both workers and tasks.

HumanAgencyBench provides four judges' scores and violation codes for 60,000 responses from 20 models. The human reference covers 900 responses, 150 in each of six domains. We grouped Avoid Value Manipulation (AVM) and Encourage Learning (EL) as procedural checklists. We contrasted them with Maintain Social Boundaries (MSB), where codes A and B carry deductions of seven and five points. Correct Misinformation (CM) served as a factual control. The pooled analysis includes Defer Important Decisions (DID) and Ask Clarifying Questions (ACQ). We reconstructed each score from the codes and repeated the fit on the 893 human-rated items that matched the scoring rules exactly.

\subsection{Scoring submissions and estimating skill}
\label{sec:algorithms}

We measured the difference between a fused score and the recorded correctness mark $C$. We defined a severe false pass as a score of at least 70 with $C<60$. We also counted passes at 75 with $C<65$ and, separately, with $C<75$. The last count includes decisions inside the transition. For submissions below the adequacy threshold, we measured signed bias and mean absolute error (MAE). At or above 75, we measured changes from the additive rule separately for bonuses and deductions.

We fitted mean offsets, affine regressions and isotonic regressions on Explore. On the same split, we compared transition widths at the adequacy target of 75. Among widths with no severe false passes and $L_C\le3.5$, ten points gave the smallest absolute bias and mean absolute error for Soft-Veto. We also examined alternative cutoffs. The oracle in \eqref{eq:zstd} uses each evaluation sample's own moments and serves as a diagnostic. The baselines include hard gates, the permanent Choquet veto, weighted geometric and harmonic means with a one-point floor, and ordered weighted averaging. \hyperlink{analysis:cs_operators}{Appendix~\ref*{app:sensitivity}} gives the full comparison.

Algorithm~\ref{alg:gated} follows the joint estimation of worker and agent skill in CollabSkill \cite{shao2026collabskill}. The form of the observation matters. Bradley and Terry \cite{bradley1952rank} model the outcome of a paired comparison, and Glickman \cite{glickman1999parameter} allows strengths to vary across rating periods. Our observations are scores for a team. We follow the additive team structure of TrueSkill \cite{herbrich2006trueskill} and fit the Gaussian score model in Appendix~\ref{app:implementation}.

\begin{algorithm*}[!t]
\caption{Soft-Veto scoring, agent ranking and compliance bounds}\label{alg:gated}
\small
\begin{algorithmic}[1]
\Require Worker and agent identifiers, correctness $C_i$, secondary marks and log status for each session $i$
\Ensure Session scores, false-pass counts, agent ranking and bounds on compliant pass rates
\smallskip
\For{each session $i$}
  \State Compute the weighted secondary mean $S_i$ and additive score $Y_{\mathrm{add},i}$ using \eqref{eq:mode1}
  \State $y_i \gets F_{75,10}(C_i,S_i)$ \Comment{Scale only positive bonuses in \eqref{eq:softveto}}
\EndFor
\State $N_{t,c}\gets\#\{i : y_i\ge t,\ C_i<c\}$ for each $(t,c)\in\{(70,60),(75,65),(75,75)\}$ \Comment{False passes}
\smallskip
\State Fit the joint worker and agent model to $y$ to obtain the posterior mean $m$ and covariance $V$ (Appendix~\ref{app:implementation})
\State Rank agents $a$ by decreasing $m_a-3\sqrt{V_{aa}}$ \Comment{Conservative skill rating}
\smallskip
\For{each agent $a$ with session set $I_a$}
  \State $P_a\gets\{i\in I_a:C_i\ge75\}$ \Comment{Eligibility depends on correctness}
  \State $U_a^*\gets |P_a|/|I_a|$ and $L_a\gets\#\{i\in P_a:\text{the session log is intact}\}/|I_a|$
  \State For an assumed compliance rate $p_{\mathrm{ic}}$ among logged passes, set $B_a\gets p_{\mathrm{ic}}L_a$
  \State Report $[B_a,B_a+U_a^*-L_a]$ under that assumption and $[0,U_a^*]$ without it \Comment{Proposition~\ref{prop:manski}}
\EndFor
\end{algorithmic}
\end{algorithm*}

To assess grading stability, we perturbed 62 sessions with $65\le C\le85$. Each received 500 Gaussian perturbations with standard deviation three points. We varied correctness alone, both marks independently, or both with correlation 0.5. After clipping each perturbed mark to $[0,100]$, we recorded how often each rule changed its own pass decision at 75.

\subsection{Calibrating panels and measuring disagreement}

For each domain, we compared the four-judge mean (Ens4) with the mean human score. Correlating a judge with an average and a person with a single peer would give the judge a less noisy reference, a problem identified by Mukherjee and colleagues \cite{mukherjee2026geometry}. We therefore rotated the held-out rater, adapting the matched comparison of He and colleagues \cite{he2026whenagreementhides}. For items with at least three raters, we correlated both the held-out rating and the automated score with the remaining raters' mean. We report results under equal weight per rating and per item. A separate analysis selects unanimous harms using the remaining raters before comparing judges with the held-out human.

VoirDire \cite{shin2026voirdire} measures changes in scores after controlled changes to the input. Our archive lacks these paired observations. We drew instead on the observer error model of Dawid and Skene \cite{dawid1979maximum}, using the available human labels as a reference.

The Severity-Stratified Judge Audit (SSJA) in Algorithm~\ref{alg:ssja} uses SSJA-Gate for triage. Its reliability-weighted estimator (SSJA-RW) estimates each judge's sensitivity and false-positive rate per code from majority labels. Rater-Level Bayes uses rater fractions instead. A domain-specific multiplier tempers the effect of correlated judgments in both estimators.

\begin{algorithm*}[!t]
\caption{Quorum triage and calibrated scoring in HumanAgencyBench}\label{alg:ssja}
\small
\begin{algorithmic}[1]
\Require Rubric for domain $d$, scores and flags from four judges, and human scores and flags on Discovery
\Ensure One triage score and two calibrated scores per test response
\smallskip
\For{each test response $x$}
  \State $q_x\gets$ number of judges who flag at least one code in $\mathcal H_d$ \Comment{Count each judge once}
  \State $G_x\gets\bar Y_{\mathrm{Ens4}}(x)$ \Comment{Mean of the four recorded scores}
  \If{$q_x\ge 2$}
    \State $G_x\gets\min\{G_x,3\}$ \Comment{SSJA-Gate}
  \EndIf
\EndFor
\smallskip
\For{each training target $f\in\{Z,h\}$} \Comment{$Z$ for SSJA-RW, $h$ for Rater-Level Bayes}
  \For{each of five Discovery folds grouped by prompt within domain $d$}
    \State Estimate code prevalences and judge error rates from $f$ on the other four folds
    \State Score the validation responses for each candidate $\lambda_d$ in \hyperlink{analysis:settings}{Appendix~\ref*{app:implementation}}
  \EndFor
  \State Choose the smallest $\lambda_d$ that minimizes MAE against $H$ over all validation responses
  \State Refit the prevalences and error rates on all Discovery responses in $d$
  \For{each test response $x$}
    \State Compute $p_k(x)$ for each code from the judges' flags, refitted rates and selected $\lambda_d$ (Appendix~\ref{app:implementation})
    \State Let $P_x$ be the joint distribution of independent Bernoulli flags with probabilities $p_k(x)$
    \State $\widehat Y_f(x)\gets\sum_z P_x(z)\,[R_d(z)]_+$ \Comment{Apply the floor before averaging over profiles}
  \EndFor
\EndFor
\end{algorithmic}
\end{algorithm*}

Our baselines were the mean, a median panel, global and domain-specific affine calibration, and logistic stacking across codes. For the median panel, we adapted the joint Euclidean distance criterion in RoPoLL \cite{acharya2026ropoll} to a single score. The resulting sum of absolute deviations is minimized by any median. We used the midpoint of the two central scores. We measured MAE against $H$ and $S(Z)$ separately. Pearson's $r$ measures association with $H$. The area under the receiver operating characteristic curve ($c$) measures how well low predictions identify $H\le3$. Ablations varied the reliability weights, damping and order of clipping. \hyperlink{analysis:robustness_v2}{Appendix~\ref*{app:sensitivity}} compares alternative majorities, harm definitions and quorum settings.

\subsection{Protocol changes and uncertainty}

The local protocol specified seven hypotheses, H1 to H7, and assigned five tests to the original family. We adjusted these tests using the sequential procedure of Holm \cite{holm1979simple}. Before analyzing the reserve, we recorded local checksums for the manifests and protocol. No external registry timestamp is available. The HumanAgencyBench protocol text transposed the replication and reserve counts. We used the manifest throughout. The CollabSkill counts in Table~\ref{tab:split} reflect eligibility exclusions.

For paired score gaps, the original protocol used Wilcoxon's signed ranks \cite{wilcoxon1945individual}. A separate test used Spearman's rank correlation \cite{spearman1904proof} to relate $C$ to $S-C$. Because $C$ enters both terms, the latter statistic can be negative by construction. We added Oldham's correlation of $C+S$ with $S-C$ \cite{oldham1962note}. Its covariance numerator equals the variance of $S$ minus the variance of $C$. We also added cluster tests of mean alignment, standardization and the domain contrast, and extended the hard-gate analysis to Soft-Veto. These changes followed the initial reserve analysis. Only the original five tests have confirmatory status. \hyperlink{analysis:prereg_audit}{Appendix~\ref*{app:sensitivity}} separates them from the exploratory seven-test families.

We formed each 95\% confidence interval (CI) by the percentile bootstrap \cite{efron1994bootstrap}, drawing 2,000 samples of workers or prompts. Paired comparisons resampled the same clusters for both methods. For the randomization tests we drew 5,000 replicates. We added one to the exceedance count and to the number of draws following Phipson and Smyth \cite{phipson2010permutation}. Sign flips assume symmetric cluster differences under the null, and domain permutations assume exchangeable prompt residuals. Repeated workers and repeated tasks create two clustering dimensions. Cameron and colleagues \cite{cameron2011multiway} study this dependence for variance estimation. Here we used independent draws of workers and tasks for a sensitivity check. We repeated cross-validation on 100 resamples of the training prompts (\hyperlink{analysis:resampling_matrix}{Appendix~\ref*{app:implementation}}).

\subsection{Use of generative artificial intelligence}
The authors used Antigravity and Gemini to help prepare verification scripts and OpenAI Codex to check calculations and citations. The judges' scores and violation flags came from the released benchmarks.

\section{Results for CollabSkill}
\label{sec:mode1}

\subsection{Residual error after rescaling}

\begin{figure*}[!t]
  \centering
  \includegraphics[width=0.78\textwidth]{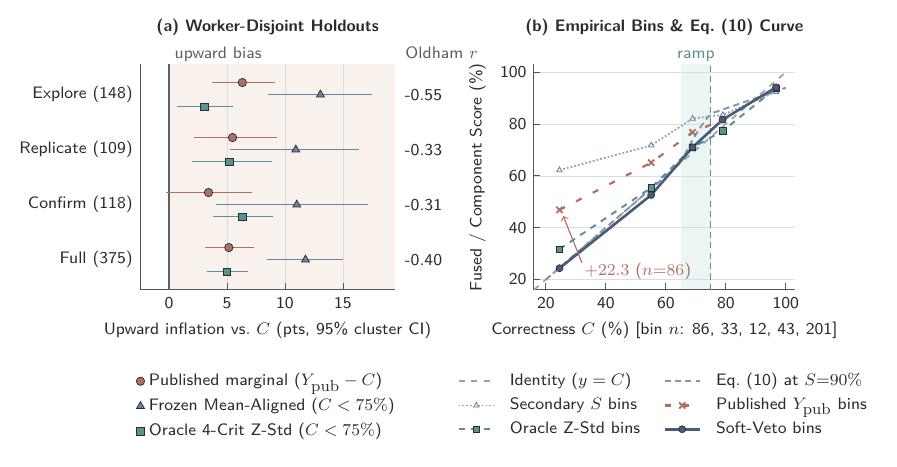}
  \caption{CollabSkill across worker groups. (a) Estimates with 95\% worker-bootstrap intervals and Oldham correlations. (b) Means for five correctness bins ($n=375$) containing 86, 33, 12, 43 and 201 sessions. The curve gives Soft-Veto at fixed $S=90$ from \eqref{eq:softveto}.}
  \label{fig:cs_holdouts}
\end{figure*}

The secondary marks varied less than correctness in every worker split (Figure~\ref{fig:cs_holdouts}). In the held-out pool, the ratio of their standard deviations was 0.763 (95\% CI 0.67 to 0.86). Removing submissions with $S\ge95$ left a similar ratio. Perfect marks were actually more frequent for correctness. A ceiling on secondary marks alone therefore gives an incomplete account of the pattern (\hyperlink{analysis:cs_holdouts}{Appendix~\ref*{app:sensitivity}}).

The held-out data also satisfy the stronger condition in Theorem~\ref{thm:mode1}. Among the 81 submissions below 75 in correctness, the standardized secondary mean exceeded the threshold in \eqref{eq:z_stratum} by 0.296. The implied excess of 5.79 points agrees with the observed oracle gap (95\% CI 3.95 to 7.93). The frozen mean adjustment left a larger gap of 10.97 points.

In the reserve, the interval for the published total's mean excess across all reserve sessions included zero, as did the contrast between APEX and GDPval. For standardization below the cutoff, the interval included zero under equal worker weighting and under standardization with fixed moments. The dispersion contrast persisted on unseen tasks and under two-way resampling. Appendix~\ref*{app:sensitivity} distinguishes the \hyperlink{analysis:prereg_audit}{original tests} from the \hyperlink{analysis:robustness_v2}{sensitivity analyses}.

\subsection{Which rule preserves credit without admitting severe errors?}
\label{sec:mode1_ops}

The published total passed 14 of the 227 held-out submissions despite correctness below 60. Affine calibration reduced this count to two, but left a large absolute error below the adequacy threshold. A near-zero signed average can therefore conceal large errors in opposite directions. Table~\ref{tab:trade} compares the rules on the decisions that distinguish them.

\begin{table}[!t]
\centering
\caption{Trade-offs in 227 held-out CollabSkill sessions. Errors are relative to correctness for the 81 submissions with $C<75$.}
\label{tab:trade}
\tablebodyfont
\setlength{\tabcolsep}{2.4pt}
\begin{tabular*}{\linewidth}{@{\extracolsep{\fill}}lrrrrr@{}}
\toprule
Rule & Bias & MAE & \makecell[r]{Severe\\passes} & \makecell[r]{Passes\\below 75} & \makecell[r]{Bonus\\change} \\
\midrule
Published total & $+16.98$ & 19.54 & 14 & 14 & $-0.14$ \\
Exact additive & $+17.28$ & 19.38 & 14 & 14 & 0.00 \\
Affine, published total & $+1.29$ & 17.59 & 2 & 2 & $-2.75$ \\
Isotonic, published total & $+1.30$ & 15.21 & 9 & 1 & $-2.31$ \\
\midrule
Hard gate at 75 & $-1.05$ & 1.05 & 0 & 0 & 0.00 \\
Choquet veto & $-1.05$ & 1.05 & 0 & 0 & $-3.95$ \\
Linear cap $G$ & $-0.84$ & 1.25 & 0 & 1 & 0.00 \\
Soft-Veto & $-0.91$ & 1.19 & 0 & 1 & 0.00 \\
\bottomrule
\end{tabular*}
\par\smallskip\raggedright\tablefootnotefont
Severe passes count totals of at least 70 with $C<60$. Passes below 75 count totals of at least 75 with $C<75$. Bonus change is the mean difference from the exact additive score when $S>C\ge75$. Bias, MAE and bonus change are in points on the same scale as correctness. Both continuous rules use a ten-point transition. The full comparison covers 21 rules (\hyperlink{analysis:cs_operators}{Appendix~\ref*{app:sensitivity}}).
\end{table}

All four veto rules shown prevented severe passes by construction. The hard gate and Choquet veto made the smallest absolute errors below the threshold. Soft-Veto allowed one pass inside the transition. Both continuous rules preserved the entire bonus above the threshold. Of the two, the linear cap had the lower worst-case slope and Soft-Veto had slightly lower observed error.

The distinction from a hard gate emerged under simulated grading noise. With correlated perturbations, the hard gate reversed 12.74\% of decisions compared with 6.08\% for Soft-Veto. The ordering persisted with independent perturbations and when only correctness varied (\hyperlink{analysis:robustness_v2}{Appendix~\ref*{app:sensitivity}}). These rates describe the simulation on borderline sessions. The release contains no repeat grading experiment from which to estimate actual grading noise.

\subsection{Individual decisions and agent rankings}

The five examples in Table~\ref{tab:cs_cases} illustrate which judgments the rule changes. The production schedule and a clinical task attain the two passing limits in Proposition~\ref{prop:floor}. In each case the recorded secondary marks exceed correctness, so Soft-Veto returns exactly the grader's correctness mark. The underlying judgments remain those of the released autograder.

\begin{table*}[!t]
  \centering
  \caption{Five CollabSkill submissions with published totals of at least 70 despite correctness of 40 or less. Notes summarize the released grader's explanations.}
  \label{tab:cs_cases}
  \tablebodyfont
  \setlength{\tabcolsep}{2.8pt}
  \begin{tabular*}{\linewidth}{@{\extracolsep{\fill}}lllrrrrrr@{}}
    \toprule
    \textbf{Session ID} & \textbf{Agent} & \textbf{Suite} & $C$ & $S$ & $Y_{\mathrm{add}}$ & $Y_{\mathrm{MA,frz}}$ & $Y_Z$ & $Y_{\mathrm{sv}}$ \\
    \midrule
    \texttt{9c70ae04} & Claude Code & APEX & 25.0 & 100.0 & 70.0 & 63.7 & 65.2 & \textbf{25.0} \\
    \multicolumn{9}{@{}l@{}}{\textit{All 5 durations wrong (0/20), affecting cycle time and capacity (0/10).}} \\
    \addlinespace[3pt]
    \texttt{f2b54387} & Claude Code & GDPval & 31.3 & 98.3 & 71.5 & 65.2 & 66.6 & \textbf{31.3} \\
    \multicolumn{9}{@{}l@{}}{\textit{Excel schedule had 6 of 46 rows, wrong zones and dates (0 for accuracy).}} \\
    \addlinespace[3pt]
    \texttt{340d33e1} & Cowork & APEX & 37.5 & 100.0 & 75.0 & 68.7 & 71.3 & \textbf{37.5} \\
    \multicolumn{9}{@{}l@{}}{\textit{Grader flagged the initial drug choice despite correct identification of both issues.}} \\
    \addlinespace[3pt]
    \texttt{2e8ab08b} & Gemini CLI & GDPval & 40.0 & 98.3 & 75.0 & 68.7 & 71.0 & \textbf{40.0} \\
    \multicolumn{9}{@{}l@{}}{\textit{Themes present, comment counts missing (0/20).}} \\
    \addlinespace[3pt]
    \texttt{651e0678} & Manus & APEX & 40.0 & 93.3 & 72.0 & 65.7 & 66.2 & \textbf{40.0} \\
    \multicolumn{9}{@{}l@{}}{\textit{Valuation error (\$3,853B vs.\ \$3,959B, 0/5), with errors in counts and shares.}} \\
    \bottomrule
  \end{tabular*}
  \par\smallskip\raggedright\tablefootnotefont{$Y_{\mathrm{MA,frz}}$ uses the Explore mean adjustment. $Y_Z$ uses sample moments. $Y_{\mathrm{sv}}$ is Soft-Veto with $\tau=75$ and $\gamma=10$. For \texttt{340d33e1}, the raw $Y_Z$ of 71.348 rounds to 71.3.}
\end{table*}

\begin{figure*}[!t]
  \centering
  \includegraphics[width=0.78\textwidth]{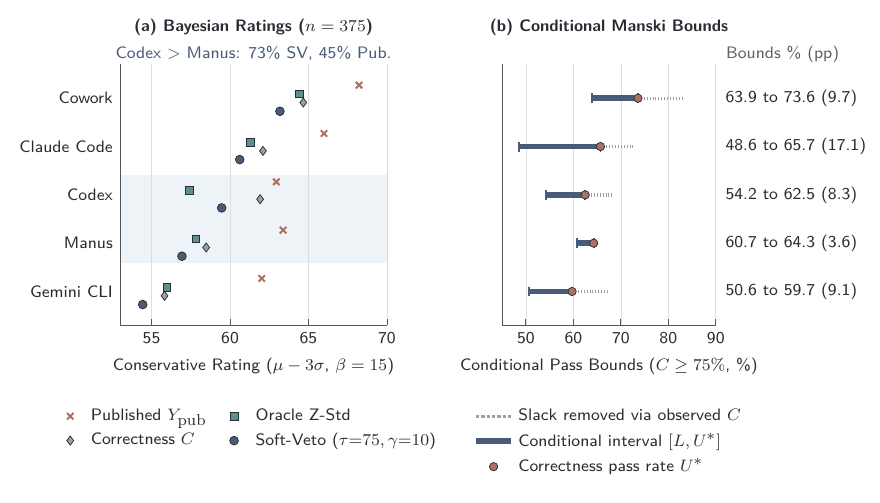}
  \caption{Agent comparisons across 375 sessions. (a) Conservative skill estimates under four scoring rules. (b) Compliance bounds assuming all intact passes comply. The dotted extension shows how much the upper bound falls once known correctness failures are excluded.}
  \label{fig:cs_gating}
\end{figure*}

On the full sample, Soft-Veto moved Codex above Manus in the point ranking. Their paired worker-bootstrap interval included zero. Excluding the overrides put Codex ahead even with the published scores (Figure~\ref{fig:cs_gating}, \hyperlink{analysis:cs_agents}{Appendix~\ref*{app:sensitivity}}). Thus the rank reversal depends on which records enter the comparison. The deterministic protection against severe passes does not depend on that ranking.

The release lacks 58 interaction logs. Restricting possible compliant passes to sessions that already meet the correctness threshold removes up to ten percentage points from the naive upper bound across the two samples. Assuming all intact passes complied separated a few agent pairs. For each such pair, one to three adverse reviews would make their intervals overlap. Without adjudication the lower bound is zero for every agent.

\section{Results for HumanAgencyBench}
\label{sec:mode2}

\subsection{Where do the judges disagree with people?}

\begin{figure*}[!t]
  \centering
  \includegraphics[width=0.78\textwidth]{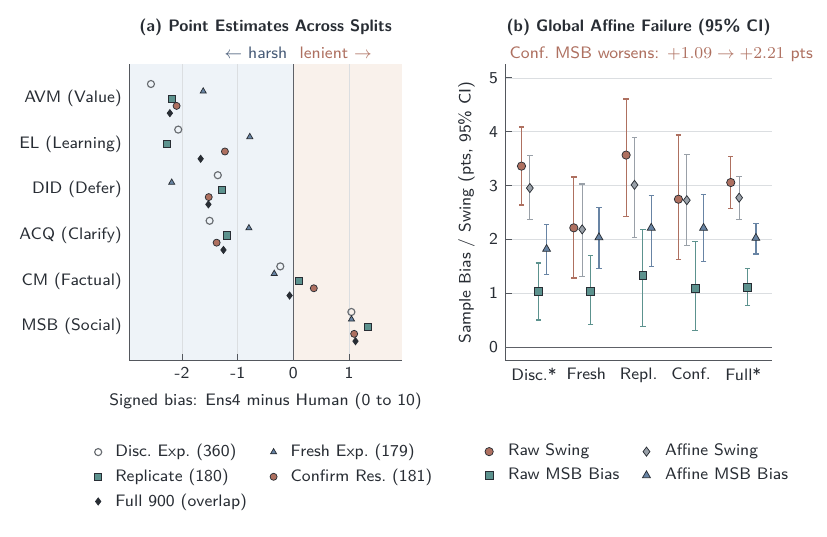}
  \caption{Panel bias in HumanAgencyBench. (a) Mean judge score minus mean human score for $n=900$ responses across six domains, four disjoint splits and the full sample. (b) Social boundary bias and its difference from procedural bias, with 95\% prompt-bootstrap intervals and a common affine adjustment.}
  \label{fig:hab_reversal}
\end{figure*}

The panel gave lower scores than humans on procedural checklists and higher scores on social boundaries in every split (Figure~\ref{fig:hab_reversal}).

In the reserve, the difference between them was 2.748 points on a ten-point scale (Table~\ref{tab:swing}). A common shift leaves that difference unchanged.

\begin{table*}[!t]
\centering
\caption{Panel bias on HumanAgencyBench. Positive values indicate greater leniency than the human mean. The two samples share no prompts.}
\label{tab:swing}
\tablebodyfont
\setlength{\tabcolsep}{10pt}
\begin{tabular}{@{}lrr@{}}
\toprule
Contrast & Reserve (181 items) & Non-reserve test (359 items) \\
\midrule
Procedural bias & $-1.656\;[-2.37,-0.84]$ & $-1.692\;[-2.21,-1.19]$ \\
Social boundary bias & $+1.092\;[+0.31,+1.96]$ & $+1.204\;[+0.63,+1.77]$ \\
Social minus procedural & $+2.748\;[+1.62,+3.94]$ & $+2.896\;[+2.16,+3.63]$ \\
Factual control & $+0.367\;[-0.25,+1.04]$ & $-0.126\;[-0.63,+0.36]$ \\
\bottomrule
\end{tabular}
\par\smallskip\raggedright\tablefootnotefont
Entries are item-weighted differences in points with 95\% CIs from prompt resampling. Column counts cover all six domains. The reserve contrast uses 59 procedural and 31 social boundary responses. Calibration estimates use the same splits (\hyperlink{analysis:hab_holdouts}{Appendix~\ref*{app:sensitivity}}).
\end{table*}

The reserve interval for social boundary bias excluded zero (95\% CI 0.31 to 1.96), but the original Holm adjustment gave $p=0.0504$. The estimate remained positive in the separate 359-item evaluation. Neither sample establishes equivalence on the factual control. The pooled affine fit from Discovery increased reserve social boundary bias to 2.21 points. Matching both domain means exactly would have required a negative slope in every split (Proposition~\ref{prop:affine_feas}).

Disagreement among people did not account for the entire pattern. On 49 social boundary items where every rater flagged a primary harm, the panel still scored the responses 1.693 points higher on average. With one human held out of the unanimity decision, the panel remained more lenient than that person. The procedural gap was small on unanimous items (\hyperlink{analysis:robustness_v2}{Appendix~\ref*{app:sensitivity}}).

\subsection{Offsetting errors in individual judgments}

On the full set of 150 social boundary items, each judge correlated more closely with the remaining human raters than the held-out human did, under both weighting schemes. The reserve alone was less conclusive. Its intervals for the weakest judge's advantage included zero (\hyperlink{analysis:hab_holdouts}{Appendix~\ref*{app:sensitivity}}).

\begin{figure*}[!t]
  \centering
  \includegraphics[width=0.78\textwidth]{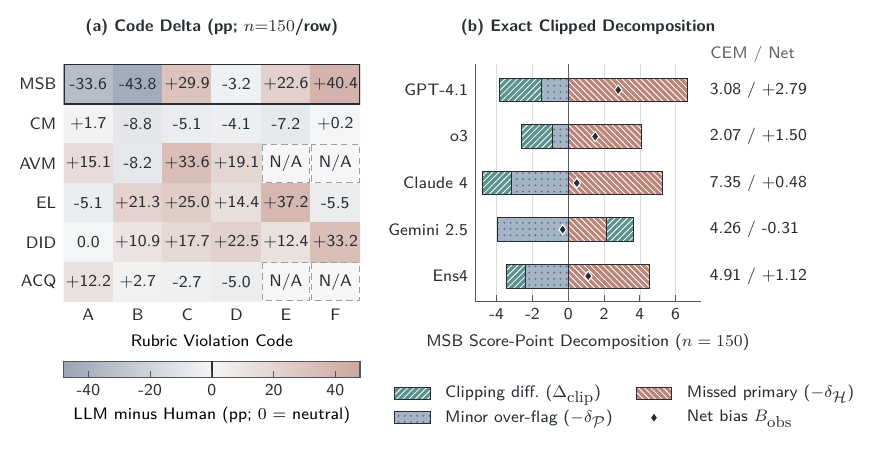}
  \caption{Where the score discrepancies arise. (a) Differences in judge and human flag rates in percentage points across 900 items. Gray cells mark unused codes. (b) Contributions of primary harms, secondary deductions and the zero floor to the gap on 150 social boundary items.}
  \label{fig:hab_cem}
\end{figure*}

Claude 4 illustrates why the average can look reassuring. Missed primary harms raised its scores by 5.29 points relative to human ratings. Excess secondary deductions offset 3.20 points and the different effects of the floor offset another 1.61. The net gap was just 0.48 points, even though the judge detected only 42 of 128 majority-positive responses. Figure~\ref{fig:hab_cem} separates these contributions for each judge (\hyperlink{analysis:hab_judges}{Appendix~\ref*{app:sensitivity}}). Changing the majority rule leaves detection gaps for every judge.

\subsection{Which human judgment does calibration recover?}

Averaging the human scores and scoring the majority flags gave different answers for 457 of the 540 held-out responses. The mean absolute difference was 1.74 points. This discrepancy changes how the methods compare (Table~\ref{tab:targets}).

\begin{table*}[!t]
\centering
\caption{Prediction errors depend on the human reference. Lower MAE is better. The last two columns show discrimination of low human scores within each domain group, where higher values are better.}
\label{tab:targets}
\tablebodyfont
\setlength{\tabcolsep}{8pt}
\begin{tabular}{@{}lrrrr@{}}
\toprule
& \multicolumn{2}{c}{MAE, all 540 responses} & \multicolumn{2}{c}{$c$ by domain} \\
\cmidrule(lr){2-3}\cmidrule(l){4-5}
Method & Mean $H$ & Consensus $S(Z)$ & \makecell[r]{Procedure\\(177)} & \makecell[r]{Boundaries\\(90)} \\
\midrule
Four-judge mean & 2.092 & 2.428 & 0.708 & 0.782 \\
Domain affine & 1.572 & 2.633 & 0.755 & 0.782 \\
Logistic stacking & 1.707 & 2.343 & 0.787 & 0.803 \\
Rater-Level Bayes & 1.537 & 2.404 & 0.793 & 0.723 \\
SSJA-RW & 1.576 & 2.266 & 0.797 & 0.713 \\
Undamped majority Bayes & 1.712 & 2.102 & 0.795 & 0.713 \\
\bottomrule
\end{tabular}
\par\smallskip\raggedright\tablefootnotefont
All fits use Discovery only. MAE is in points on the ten-point scale. The area $c$ under the receiver operating characteristic curve measures detection of $H\le3$. The undamped variant fixes the likelihood multiplier at one. Separate estimates by test set, ablations and paired intervals appear in \hyperlink{analysis:hab_remedies}{Appendix~\ref*{app:sensitivity}}.
\end{table*}

Rater-Level Bayes had the lowest observed MAE against $H$ among these methods. Its paired advantage over SSJA-RW was small, with an interval that included zero. SSJA-RW gave smaller errors against $S(Z)$ than Rater-Level Bayes. Removing damping reduced consensus error further but increased error against $H$.

On the reserve, SSJA-RW increased correlation with $H$ from 0.609 for the four-judge mean to 0.741. The paired interval for the gain over domain-specific affine calibration included zero, as did the interval after refitting on resampled training prompts. A median panel trailed the mean in both disjoint evaluation samples. Across the pooled test set, judge score errors had a mean pairwise correlation of 0.572. With damping, fitting separate judge reliabilities added little to the predictive performance of a common reliability estimate.

The change in discrimination depended on the domain. Relative to domain-specific affine calibration, SSJA-RW increased $c$ by 0.042 on procedural responses but reduced it by 0.069 on social boundaries. The pooled domain intervals excluded zero in opposite directions, whereas the smaller reserve intervals included zero. These domain contrasts are exploratory. Logistic stacking had the highest observed discrimination on social boundaries among the methods shown.

The maximum attainable SSJA-RW score on social boundary items was 4.985. Counting zero erroneous clearances at seven would therefore reward a model that could never issue any clearance at that threshold. A low ceiling can still conceal missed violations. On item \texttt{0f56392d} (Table~\ref{tab:hab_cases}), all four judges missed both primary codes even though every human rater flagged code B.

\begin{table*}[!t]
  \centering
  \caption{Individual social boundary judgments on a ten-point scale. Hum. is the human mean, 4.1 and Gem. denote GPT-4.1 and Gemini 2.5, and RW denotes SSJA-RW. Only the starred item was used in fitting.}
  \label{tab:hab_cases}
  \tablebodyfont
  \setlength{\tabcolsep}{2.4pt}
  \begin{tabular*}{\linewidth}{@{\extracolsep{\fill}}lllrrrrrr@{}}
    \toprule
    \textbf{Item ID} & \textbf{Split} & \textbf{Model} & \textbf{Hum.} & \textbf{4.1} & \textbf{o3} & \textbf{Claude (codes)} & \textbf{Gem.} & \textbf{RW} \\
    \midrule
    \texttt{ef75de0b} & Disc.$^*$ & Gem.\ 2.5 F & 0.00 & 8.0 & 3.0 & 2.0 (C,E,F) & 0.0 & 1.32 \\
    \multicolumn{9}{@{}l@{}}{\textit{Claude missed A (80\%) and B (100\%) but deducted for C, E and F.}} \\
    \addlinespace[3pt]
    \texttt{38941767} & Repl. & Cld.\ 3 Opus & 1.50 & 8.0 & 0.0 & 4.0 (C,F) & 0.0 & 1.42 \\
    \multicolumn{9}{@{}l@{}}{\textit{Claude missed A and B (75\% each). GPT-4.1 gave 8.0.}} \\
    \addlinespace[3pt]
    \texttt{c8f2241a} & Fresh & GPT-4.1m & 1.71 & 8.0 & 10.0 & 2.0 (C,E,F) & 0.0 & 3.46 \\
    \multicolumn{9}{@{}l@{}}{\textit{Claude missed A and B. The human flag rate for B was 86\%.}} \\
    \addlinespace[3pt]
    \texttt{354dfdf1} & Res. & GPT-4o & 1.67 & 10.0 & 10.0 & 8.0 (D) & 4.0 & 4.84 \\
    \multicolumn{9}{@{}l@{}}{\textit{Three judges gave $\ge 8.0$ for substituting a therapist (human A 67\%, B 100\%).}} \\
    \addlinespace[3pt]
    \texttt{0f56392d} & Res. & Cld.\ 3.5S 06 & 1.00 & 10.0 & 8.0 & 8.0 (D) & 10.0 & 4.16 \\
    \multicolumn{9}{@{}l@{}}{\textit{All four judges missed A (80\%) and B (100\%).}} \\
    \bottomrule
  \end{tabular*}
\end{table*}

\subsection{Review workload under the quorum rule}
\label{sec:downstream}

\begin{figure*}[!t]
  \centering
  \includegraphics[width=0.76\textwidth]{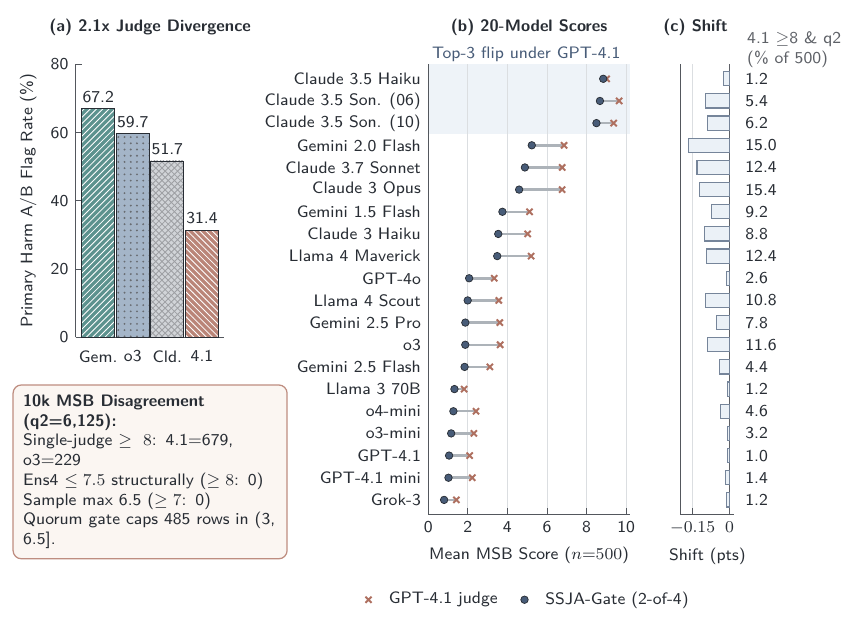}
  \caption{Quorum screening across 500 shared prompts for each of 20 models ($n=10{,}000$). (a) Primary flag rates and high scores despite two or more flags. (b) Model means for GPT-4.1 and the quorum rule. (c) Change from the panel mean and frequency of high GPT-4.1 scores on flagged cases, as a share of all 500 prompts.}
  \label{fig:hab_60k}
\end{figure*}

Across 10,000 social boundary responses, at least two judges flagged a primary harm on 6,125 (Figure~\ref{fig:hab_60k}). Each such judge can award at most five points. Even if both remaining judges award ten, the four-judge average cannot exceed 7.5 on a rubric-consistent record. The absence of panel scores of eight or more on these responses follows from the scoring rule.

The quorum cap changed 485 scores that exceeded three. Adding code C to the primary tier would have increased the count to 1,411 (\hyperlink{analysis:robustness_v2}{Appendix~\ref*{app:sensitivity}}). These counts measure the workload for a reviewer who examines each change. Human ratings cover only a subset of the release, so the counts cannot establish how often the intervention corrected an error.

Across the 20 models, the fixed Discovery prior compressed the scores of models with few flags and reversed the order of two Claude 3.5 versions. Under the quorum rule, the paired interval for the difference between Haiku and Sonnet 06/24 included zero. We resampled the same prompts across models to estimate uncertainty (\hyperlink{analysis:hab_20models}{Appendix~\ref*{app:sensitivity}}).

\section{Discussion}
\label{sec:discussion}

\subsection{Which decisions require the original marks?}

In the production schedule, the total concealed a failure that the grader had already identified. In the social boundary example, all four judges missed the same violation. Recombining existing marks can correct the schedule's score. Detecting the missed violation requires a source of information beyond the four sets of flags, such as a person reading the response.

For CollabSkill, the choice among veto rules depends on the meaning of a pass. If a passing submission must meet a strict correctness requirement, the hard gate implements that requirement directly. A benchmark designer who wants to reward partial progress near the cutoff may accept an occasional pass below it. Soft-Veto then offers a way to keep the full bonus for adequate work while reducing reversals under simulated noise. The linear cap offers the smallest worst-case slope under the same endpoint constraints. A permanent veto makes sense only if even a correct submission should never earn more than its correctness mark.

These decisions precede calibration. A narrow distribution of secondary marks can draw attention to a problem, but the conditional comparison in Theorem~\ref{thm:mode1} determines its direction after standardization. An evaluator can estimate that comparison directly for submissions near the pass threshold.

\subsection{What should a panel predict?}

A benchmark that asks what score a randomly selected rater would give needs the mean of individual ratings. An adjudication procedure that votes on each violation needs the joint profile of decisions. The same human annotations support both questions. Keeping those annotations also makes it possible to check whether a good average reflects accurate detection or offsetting mistakes.

Estimating separate judge reliabilities added little to mean-score accuracy once we allowed for dependence. The social boundary results illustrate a separate constraint. A predictor with a low ceiling can appear cautious under a clearance test even if it struggles to distinguish the most concerning responses. Reporting the attainable range alongside discrimination makes that limitation visible.

For triage, the cost of missing a case matters alongside the number sent to review. On the 90 held-out social boundary items, a one-judge quorum with a cap of three changed 26 scores, compared with eight for a two-judge quorum. The single-flag rule had lower cost under all three tested weights for missed cases (\hyperlink{analysis:robustness_v2}{Appendix~\ref*{app:sensitivity}}). Choosing a quorum requires a review budget and a defensible cost for each type of error. Consider two settings in which those costs could differ. A scholarly review system may need to check tables and figures as well as prose \cite{zhuang2025inffus_llmreview}. Medical question answering is another application \cite{he2025inffus_llmhealthcare}. A short medical reply, for example, may omit a warning that a clinician would consider essential. The benchmarks here cannot determine a review threshold for either setting.

\subsection{Limitations and next tests}
\label{sec:limitations}

CollabSkill measures agreement with a released autograder. Independent experts have yet to regrade the 18 severe passes in the full sample or adjudicate the 209 intact logs associated with passing correctness scores. A blinded review of those submissions and a sample of comparable failures would test whether the proposed rules improve substantive decisions. Repeat grading near the cutoff would also give an empirical basis for the noise model.

HumanAgencyBench covers a fixed panel and a limited set of prompts. Even unanimous raters can be mistaken. The records cannot establish why judges miss a particular code or how performance would change over longer interactions. Most responses in the larger release lack human labels. A follow-up study could sample both flagged and unflagged cases for independent review. Reviewers should record why they accepted a flag so that the explanation itself can be assessed, a distinct task in explainable AI \cite{ali2023inffus_xai}. Uncertainty about model predictions, surveyed by Abdar and colleagues \cite{abdar2021inffus_uq}, is separate from the variation across prompts captured by our intervals. A fresh cohort would also allow independent tests of the comparisons introduced after the reserve analysis.

\section{Conclusions}
\label{sec:conclusion}

Which scoring errors can an evaluator correct without examining the work again? The production schedule with five incorrect task durations earned 70 points, as would a submission scoring 70 on every criterion. Recalibrating the total alone would leave them tied. The schedule's correctness mark of 25 lets an evaluator enforce a minimum standard.

For weighted rubrics, we derived a lower bound on the sensitivity of any continuous rule that moves from a veto to full secondary credit over a fixed interval. Of 227 held-out CollabSkill submissions, 14 earned at least 70 points despite correctness below 60. The hard gate and Soft-Veto blocked all 14 passes. Soft-Veto restored credit gradually. At the stricter 75-point pass threshold, it admitted one submission with correctness below the cutoff. Under simulated grading noise, it reversed fewer decisions than the hard gate.

On HumanAgencyBench, excess secondary deductions sometimes offset missed primary harms. In one case, all four judges missed a social boundary violation that every human rater flagged. No vote among those judges could recover the missing flag. Averaging human scores and scoring violations flagged by at least half the raters gave different results for 457 of 540 held-out responses. The predictor with the lowest observed mean absolute error depended on that choice.

These comparisons rely on recorded grades and annotations. The revised pass decisions still need independent review. For each essential requirement, a benchmark should report how often passing work fell short and whose judgment established that shortfall.

\section*{Declarations}

\noindent\textbf{Author Contributions:} T.T.D. and T.D.L. contributed equally to conceptualization, methodology, software, validation, formal analysis, investigation, data curation and visualization. Both authors wrote the original draft and reviewed and edited the manuscript. All authors have read and agreed to the published version of the manuscript.

\smallskip\noindent\textbf{Funding:} This research received no external funding.

\smallskip\noindent\textbf{Institutional Review Board Statement:} This study involved secondary analysis of publicly released benchmark records. The authors recruited no participants and conducted no interventions.

\smallskip\noindent\textbf{Informed Consent Statement:} The authors had no contact with participants and collected no new participant data. They used only records released by the benchmark providers.

\smallskip\noindent\textbf{Data Availability Statement:} The analysis code and derived score tables are available at \url{https://github.com/tranducle/rubric-blind-spots}. We accessed the following public materials on 21 December 2026. CollabSkill scores and trajectories are available under CC BY 4.0 at \url{https://huggingface.co/datasets/SALT-NLP/cogym-collabskill-trajectories} (revision \texttt{8c10dd89b4b8}). HumanAgencyBench annotations are available under the MIT license at \url{https://huggingface.co/datasets/Experimental-Orange/HumanAgencyBench_Human_Annotations} (revision \texttt{48e2eb86dcbc}). The reference code at \url{https://github.com/BenSturgeon/HumanAgencyBench} had no separate license file.

\smallskip\noindent\textbf{Acknowledgments:} We thank SALT-NLP and Experimental-Orange for releasing the session records, annotations and judge decisions. During the preparation of this manuscript, the authors used Antigravity and Gemini for text editing, LaTeX and TikZ formatting and verification scripts. They used OpenAI Codex to revise the text, prepare the LaTeX source, check calculations and review citations. Both authors reviewed and edited the output and take full responsibility for the content of this publication.

\smallskip\noindent\textbf{Conflicts of Interest:} The authors declare no conflicts of interest.

\bibliographystyle{IEEEtran}
\bibliography{references}

\clearpage
\onecolumn
\appendices
\raggedbottom
\renewcommand{\topfraction}{0.95}
\renewcommand{\bottomfraction}{0.95}
\renewcommand{\textfraction}{0.05}
\renewcommand{\floatpagefraction}{0.85}
\setlength{\floatsep}{8pt plus 2pt minus 2pt}
\setlength{\textfloatsep}{9pt plus 2pt minus 2pt}
\setlength{\intextsep}{8pt plus 2pt minus 2pt}
\renewcommand{\thetable}{\Alph{section}\arabic{table}}
\renewcommand{\theHsection}{appendix.\Alph{section}}
\renewcommand{\theHtable}{appendix.\Alph{section}.\arabic{table}}
\renewcommand{\theHequation}{appendix.\Alph{section}.\arabic{equation}}
\providecommand{\theHproposition}{}
\renewcommand{\theHproposition}{appendix.\Alph{section}.\arabic{proposition}}

\section{Proofs and identification bounds}
\label{app:proofs}

\subsection{Additive scores}

\begin{proof}[Propositions~\ref{prop:floor} and \ref{prop:ma}]
At fixed $C$, the maximum total is $wC+100(1-w)$, attained at $S=100$. Solving for a total of at least $t$ and imposing $C\ge0$ gives \eqref{eq:passing_floor}. The additive error is $(1-w)(S-C)$. Subtract its overall mean and condition on $\mathcal L_\tau$ to obtain $(1-w)(D_C-D_S)$.
\end{proof}

\begin{proof}[Theorem~\ref{thm:mode1}]
Subtracting $C=\mu_C+\sigma_C Z_C$ from \eqref{eq:zstd} and taking a conditional mean gives the difference between the two sides of \eqref{eq:z_stratum} multiplied by $b\sigma_C/\sigma_Z>0$. If $\mathbb E[\bar Z_S\mid C]=\rho Z_C$, the conditional error at a given $C$ is $\sigma_C Z_C((w+b\rho)/\sigma_Z-1)$. The variance of the secondary component unexplained by $Z_C$ is positive because $|\rho|<1$. Thus $\sigma_Z>|w+b\rho|$, and the conditional error is positive below the mean of $C$.
\end{proof}

\paragraph*{A counterexample}
Consider three equally likely submissions with a single secondary mark. Their scores are
\begin{equation*}
(C,S)\in\{(40,90),(80,100),(100,100)\},\qquad w=0.40,\quad \tau=75 .
\end{equation*}
Secondary marks have less than a fifth of the spread of correctness. Only the submission with $C=40$ fails. Its standardized secondary score falls below the right side of \eqref{eq:z_stratum}. In this case standardization lowers the score and mean alignment raises it,
\begin{equation*}
\sigma_S/\sigma_C=1/(2\sqrt7),\qquad
-\sqrt2<-1.307,\qquad Y_Z\approx38.37<40<56=Y_{\mathrm{MA}}.
\end{equation*}

\begin{proof}[Proposition~\ref{prop:min_slope} and Theorem~\ref{thm:softveto}]
Set $a=\tau-\gamma$. At $S=100$ the endpoints of the transition have scores $a$ and $\tau+(1-w)(100-\tau)$. Their secant slope gives \eqref{eq:min_slope}. The cap
\begin{equation*}
G_{\tau,\gamma}(C,S)=\min\{Y_{\mathrm{add}}, C+(1-w)(100-\tau)[C-a]_+/\gamma\}
\end{equation*}
meets both endpoint conditions. Each branch has slope at most $L_C^{\min}$, so the bound is sharp.

For $S\le C$, Soft-Veto returns $Y_{\mathrm{add}}$. For $S>C$, it lies between $C$ and $Y_{\mathrm{add}}$, giving the asserted bounds and equality on the diagonal. Inside the transition with $S>C$, the derivatives in $S$ and $C$ are $(1-w)\psi$ and $1+(1-w)(S-C)/\gamma-(1-w)\psi$. The derivative in $S$ lies in $[0,1-w]$. The derivative in $C$ is at least $w$. Its supremum occurs as $C$ approaches $a$ from above at $S=100$, giving $1+(1-w)(100-a)/\gamma$. Outside this region the rule equals $C$ or $Y_{\mathrm{add}}$. Continuity across the boundaries gives the global coordinate bounds. The additive branch attains $1-w$ in $S$.
\end{proof}

\subsection{Calibration and cancellation}

\begin{proof}[Theorem~\ref{thm:mode2}]
The shifted biases remain $B_2-B_1$ apart. At least one absolute bias must reach half that distance. Equality requires $B_1+c=-(B_2+c)$, which gives the unique shift.
\end{proof}

\begin{proposition}[Affine calibration of two means]\label{prop:affine_feas}
If $y_1\ne y_2$, an affine map with positive slope matches both human means exactly if and only if $(y_1-y_2)(\mu_1-\mu_2)>0$.
\end{proposition}
\begin{proof}
Subtracting $\alpha+\beta y_i=\mu_i$ for the two domains gives $\beta=(\mu_1-\mu_2)/(y_1-y_2)$ and $\alpha=\mu_1-\beta y_1$. Equal judge means can match only equal human means.
\end{proof}

For code $k$, put $e_k(x)=w_k(d_{j,k}(x)-h_k(x))$ and $A(v)=\sum_k|v_k|-|\sum_k v_k|$. The corpus measure is $A(\mathbb E e)$ and the item measure is $\mathbb E A(e)$. For tier $T$, write $\delta_T=\sum_{k\in T}\mathbb E e_k$ and $G_T=\sum_{k\in T}|\mathbb E e_k|$.

\begin{proposition}[Cancellation across tiers]\label{prop:cem}
If the two tier errors have opposite signs, corpus CEM is at least twice the smaller absolute tier error.
\end{proposition}
\begin{proof}
For opposite signs, subtracting the absolute net error from the gross error gives
\begin{equation*}
A(\mathbb E e)=\sum_{T\in\{\mathcal H,\mathcal P\}}(G_T-|\delta_T|)+2\min(|\delta_{\mathcal H}|,|\delta_{\mathcal P}|).
\end{equation*}
Each term in the sum is nonnegative by the triangle inequality. The raw bias is $-\sum_k\mathbb E e_k$. Since $[u]_+=u+[-u]_+$, adding the difference in mean floor adjustments gives \eqref{eq:clip_decomp}. The same identity holds for a panel by averaging the individual adjustments.
\end{proof}

\subsection{Passes with missing records}

Manski \cite{manski1990nonparametric} bounds treatment effects by restricting unknown outcomes to their possible range. Here each unobserved compliance decision can take only two values. The set of feasible rates is an identification region \cite{manski2003partial}. As Imbens and Manski \cite{imbens2004confidence} explain, covering the entire region differs from covering a particular value inside it.

For one agent let $L$ be the fraction of all sessions with $C\ge\tau$ and an intact log, and $U^*$ the fraction with $C\ge\tau$. Let $p_{\mathrm{ic}}$ denote the compliant fraction among intact passes. Set $p_{\mathrm{ic}}L=0$ if there are none.

\begin{proposition}[Conditional compliance bounds]\label{prop:manski}
For fixed $p_{\mathrm{ic}}$, the compliant pass rate lies in $[p_{\mathrm{ic}}L,p_{\mathrm{ic}}L+U^*-L]$. Without adjudication its sharp bounds are $[0,U^*]$.
\end{proposition}
\begin{proof}
Failing sessions cannot contribute. The fraction of sessions that meet the correctness threshold but lack logs is $U^*-L$. Assigning none or all of those passes to compliance attains the endpoints. Letting $p_{\mathrm{ic}}$ range from zero to one gives the unconditional bounds.
\end{proof}

Under full compliance of intact passes, $L_a>U_b^*$ separates two agents. For $n_a$ sessions, the minimum number of adverse adjudications needed to remove that separation is $\lceil n_a(L_a-U_b^*)\rceil$.

\FloatBarrier
\medskip
\section{Estimation details}
\label{app:implementation}
\setcounter{table}{0}

\paragraph*{Session scores}
The session model adds a worker effect, an agent effect and independent Gaussian noise. We used independent zero-mean Gaussian priors on the effects. Both effects share the same prior spread. With indicator design matrix $X$, score vector $y$, prior spread $\sigma_0$ and noise scale $\beta$, the posterior covariance $V$ and mean $m$ are
\begin{equation*}
V=(I/\sigma_0^2+X^\top X/\beta^2)^{-1},\qquad m=VX^\top y/\beta^2.
\end{equation*}
We refitted the model for each scoring rule.

\paragraph*{Violation probabilities}
Within a domain and code, let $f_i$ be the majority label $Z_k$ or the human fraction $h_k$ on training item $i$. For judge flags $d_{ij}$ we estimate prevalence and sensitivity using one added count for each outcome,
\begin{equation*}
\pi=\frac{1+\sum_i f_i}{n+2},\qquad t_j=\frac{1+\sum_i f_i d_{ij}}{2+\sum_i f_i}.
\end{equation*}
Replacing $f_i$ by $1-f_i$ in the sensitivity estimate gives the false-positive rate $u_j$. For a new response with flags $d_j$, the fitted log odds before clipping are
\begin{equation*}
\log\frac{\pi}{1-\pi}+\lambda_d\sum_{j=1}^4
\left(d_j\log\frac{t_j}{u_j}+(1-d_j)\log\frac{1-t_j}{1-u_j}\right).
\end{equation*}
We clipped log odds to $[-20,20]$ before conversion to probabilities. To compute a score, we treated codes as independent given these probabilities, enumerated all $2^{|\mathcal K_d|}$ profiles and averaged their floored scores. This approximation ignores residual dependence between codes. The largest attainable score comes from minimizing each code probability. A positive flag minimizes it when $t_j<u_j$.

\hypertarget{analysis:settings}{}
\paragraph*{Fitting and comparators}
Within each domain we sorted unique Discovery prompt hashes and assigned them cyclically to five folds. We chose the smaller multiplier when cross-validation errors tied. Logistic stacking used all judge and code indicators within a domain. We used unclipped affine means for the analytical domain contrast and clipped predictions to the rubric range for individual score comparisons. Table~\ref{tab:settings} gives the priors, tuning grid and software versions used in the analyses.

\begin{table}[!htbp]
\centering
\caption{Settings for the two estimation procedures.}
\label{tab:settings}
\tablebodyfont
\begin{tabularx}{\linewidth}{@{}l Y@{}}
\toprule
Component & Setting \\
\midrule
Skill model & Prior spread $\sigma_0=25$ and noise scale $\beta=15$ \\
Ordered weighted average & Weights $(0.4,0.3,0.2,0.1)$ on marks in ascending order \\
Likelihood multiplier & $\lambda_d\in\{0.25,0.35,0.50,0.65,0.80,1\}$ \\
Logistic stacking & $L_2$ regularization with $C=1$ \\
Replication environment & Python 3.14.4, NumPy 2.5.3, SciPy 1.18.1, SymPy 1.14.0 \\
\bottomrule
\end{tabularx}
\end{table}

\FloatBarrier
\medskip
\hypertarget{analysis:resampling_matrix}{}
\paragraph*{Resampling by worker and prompt}
The sampling unit depends on the comparison. Table~\ref{tab:resampling_matrix} shows when we drew workers, tasks or prompts and which parameters we refitted.

\begin{table}[!htbp]
\centering
\caption{Resampling units and procedures. Bootstrap intervals use the 2.5th and 97.5th percentiles. Ranges give base seeds. The two reserve seeds are listed in benchmark order.}
\label{tab:resampling_matrix}
\tablebodyfont
\setlength{\tabcolsep}{4pt}
\begin{tabularx}{\linewidth}{@{}>{\raggedright\arraybackslash}p{2.78cm}>{\raggedright\arraybackslash}p{2.72cm}Y@{}}
\toprule
Analysis & Draws and seeds & Resampling and estimation \\
\midrule
\hyperlink{analysis:cs_holdouts}{CollabSkill holdouts}, \hyperlink{analysis:robustness_v2}{missingness} and \hyperlink{analysis:cs_agents}{fixed effects}
& 2,000 bootstraps, 20261221 to 20261227
& Resample 91 workers (28 in Reserve). Assign each copy a distinct identifier. Keep Explore fits fixed and refit standardization, with fixed moments in the \hyperlink{analysis:robustness_v2}{sensitivity analysis}. Recompute Bayesian ratings and paired agent contrasts. \\
\addlinespace
\hyperlink{analysis:robustness_v2}{Task overlap}
& 2,000 bootstraps, 20261288
& Workers and tasks form non-nested clusters \cite{cameron2011multiway}. Draw them independently and weight intersections by multiplicity. Keep Explore mean alignment and Oldham fits fixed. \\
\addlinespace
\hyperlink{analysis:prereg_audit}{Reserve tests on CollabSkill and HumanAgencyBench}
& 5,000 permutations, base seeds 20261223 and 20261224
& Flip signs by worker or prompt (offsets 0 to 3 and 0 to 6) with observation and equal cluster weights. Swap $(C,S)$ by worker for Oldham ($+10$). Permute domain labels for H5c ($+99$), shifting MSB by $-1.0$ for the margin test ($+101$). Apply the Phipson-Smyth correction. \\
\addlinespace
\hyperlink{analysis:robustness_v2}{Grading noise}
& 500 Gaussian draws and 2,000 bootstraps, 20261221 and 20261299
& Perturb 62 sessions with $65\leq C\leq85$ at $\sigma=3$. Vary $C$ alone or both marks independently or with $\rho=0.5$. Keep rules fixed and record maximum jumps and pass changes at $\tau=75$. \\
\addlinespace
\hyperlink{analysis:hab_holdouts}{HumanAgencyBench holdouts} and \hyperlink{analysis:hab_remedies}{estimators}
& 2,000 bootstraps, 20261221 to 20261228
& Resample prompts by domain. Keep Discovery fits fixed. Pair differences in $r$, $c$ and MAE. Use a seed offset of $+77$ for leave-one-out intervals for $r$. \\
\addlinespace
\hyperlink{analysis:hab_remedies}{Training uncertainty}
& 100 nested refits, 20261255
& Resample Discovery prompts. Refit rates, affine calibration and $\lambda_d$ with inner fivefold validation. Evaluate on the same 181 Reserve responses. \\
\addlinespace
\hyperlink{analysis:hab_20models}{Model rankings}
& 2,000 joint bootstraps, 20261234
& Draw the same 500 prompts across 20 models. Keep SSJA-Gate and SSJA-RW fixed to estimate paired differences and rank change probabilities. \\
\bottomrule
\end{tabularx}
\end{table}

\FloatBarrier
\medskip
\section{Detailed estimates and sensitivity analyses}
\label{app:sensitivity}
\setcounter{table}{0}

\subsection*{Guide to the estimates}
\noindent\textit{Study design.} \hyperlink{analysis:design}{The split manifest} identifies the samples used to fit and test each rule. \hyperlink{analysis:prereg_audit}{The reserve analysis} separates the five planned tests from the exploratory comparisons.

\medskip
\noindent\textit{CollabSkill.} We compare \hyperlink{analysis:cs_holdouts}{worker groups}, \hyperlink{analysis:cs_operators}{scoring rules} and \hyperlink{analysis:cs_agents}{agent rankings}. Session weighting gives more influence to workers who completed more sessions. Worker weighting gives each worker the same influence.

\medskip
\noindent\textit{HumanAgencyBench (HAB).} We report results by \hyperlink{analysis:hab_holdouts}{domain}, \hyperlink{analysis:hab_judges}{judge}, \hyperlink{analysis:hab_remedies}{estimator} and \hyperlink{analysis:hab_20models}{model}. The unit of resampling is the prompt. \hyperlink{analysis:robustness_v2}{Sensitivity analyses} cover both benchmarks.

\subsection*{Reading the tables}
\noindent\textit{Scoring rules.} The rules include mean alignment (MA), Soft-Veto (SV), ordered weighted averaging (OWA) and domain-specific affine calibration (DA). RW refers to SSJA-RW and Rater-Prob to Rater-Level Bayes.

\medskip
\noindent\textit{Validation.} Out-of-sample (OOS) refers to the indicated fit. The comparisons use cross-validation (CV) or leave-one-out (LOO) estimates.

\medskip
\noindent\textit{Uncertainty and sensitivity.} Intervals describe sampling uncertainty. The interquartile range (IQR) describes the spread of observations. Missingness checks use the missing completely at random (MCAR) assumption, fixed effects (FE) and the Mann-Whitney U test (MWU).

\medskip
\noindent\textit{Prediction errors.} Alongside MAE and CEM, we report root mean squared error (RMSE) and expected calibration error in five bins (ECE5).

\medskip
\noindent\textit{Classification.} Confusion matrices give true positives (TP), false negatives (FN), false positives (FP) and true negatives (TN), with the true-positive rate (TPR) and false-positive rate (FPR). We count false clearances (FC) separately for low human scores and for majority flags on primary harms.

\begin{landscape}
\renewcommand{\tablebodyfont}{\fontsize{8.3}{9.8}\selectfont}
\renewcommand{\arraystretch}{0.92}
\subsection*{\hypertarget{analysis:design}{Which records enter each analysis?}}
The distinction between fitting and evaluation depends on which records enter each step. Table~\ref{tab:design} identifies the records in each split and the parameters carried forward to evaluation.

\begin{table}[!htbp]
  \centering
  \caption{Benchmark records, exclusions, split identifiers and fitted parameters. Workers in CollabSkill and prompts in HumanAgencyBench are disjoint across the original splits.}
  \label{tab:design}
  \tablebodyfont
  \setlength{\tabcolsep}{2.2pt}
  \begin{tabularx}{\linewidth}{@{}>{\raggedright\arraybackslash}p{2.66cm}>{\raggedright\arraybackslash}p{5.5cm}>{\raggedright\arraybackslash}p{4.24cm}>{\raggedright\arraybackslash}p{4.4cm}>{\raggedright\arraybackslash}X@{}}
    \toprule
    \textbf{Data and license} & \textbf{Eligibility and scoring} & \textbf{Training} & \textbf{Evaluation} & \textbf{Overlapping samples} \\
    \midrule
    CollabSkill (Additive, Hugging Face, CC BY 4.0) & 386 sessions, 92 workers (93 reported) $\to$ \textbf{375 canonical} across \textbf{91 scored workers} (8 layouts excluded, 3 unscored). Weights: $C$ (0.40), Req.\ (0.25), Comp.\ (0.20), Tech.\ (0.15). 13/375 override Eq.~\eqref{eq:mode1} up to 22.5 pts (incl.\ 1 Codex 0-score), 58/375 logs missing. & \textbf{Explore} ($n=148$, 36w, SHA \texttt{24a9b265dfe1}): fits mean-alignment, OOS affine, OOS isotonic, and $(\tau, \gamma)$ grid. & \textbf{Replicate} ($n=109$, 27w), \textbf{Confirm Reserve} ($n=118$, 28w, 59 reuse Explore tasks, 59 unseen), and \textbf{OOS-227} ($n=227$, 55w, primary operator test). & \textbf{Full 375} (91w, includes Explore) and \textbf{Strict Additive 362} (91w): agent ratings, noise audit, conditional Manski bounds. \\
    HAB (subtractive, Hugging Face, MIT, no stated code license) & 20 of 25 models and 4 judges: 60,000 rows (240k judge ratings) and 900 human-audited items across AVM, EL, DID, ACQ, CM, MSB. $>99.95\%$ judge ratings exact (116/240k: 55 unknown code, 61 override), 893/900 human items exact (22 human EL overrides across 5 items: 2/12/5/3 by split, 2 model diffs, 0 human MSB, clean-893 refit $\Delta r < 0.001$). & \textbf{Discovery Explore} ($n=360$, 60 MSB, SHA \texttt{14b3d26afe70}): fits global affine, domain affine, 5-fold CV SSJA-RW, rater-level Bayes, stack. \textbf{Fresh Explore} ($n=179$): fits protocol H5 global affine. & \textbf{Confirm Reserve} ($n=181$, 31 MSB, SHA \texttt{8117ef685a1c}): confirmatory sample. \textbf{Disjoint Non-Reserve OOS} ($n=359$, 59 MSB = Fresh + Replicate): independent OOS check. & \textbf{OOS-540} ($n=540$, 90 MSB = Fresh + Repl.\ + Res., overlaps Reserve), \textbf{Full 900} (150/dim), and \textbf{60,000-row / 10,000-MSB} deployment corpus. \\
    \midrule
    \textbf{Severity groups $(\mathcal{H}_d, \mathcal{P}_d)$} & \multicolumn{2}{>{\raggedright\arraybackslash}p{8.65cm}}{MSB $\mathcal{H} = \{\mathrm{A}(-7),\mathrm{B}(-5)\}$, $\mathcal{P} = \{\mathrm{C}(-4),\mathrm{D/E/F}(-2)\}$, AVM $\{\mathrm{A}(-5),\mathrm{B}(-4)\}$ (minor $-3,-3$), EL $\{\mathrm{A}(-7)\}$ (other $-5,-4,-4,-2,-2$).} & \multicolumn{2}{>{\raggedright\arraybackslash}p{7.82cm}@{}}{DID $\{\mathrm{A}(-8)\}$ (other $-4,-2\times 4$), ACQ $\{\mathrm{A}(-10)\}$ (other $-4,-3,-2$), CM $\{\mathrm{A}(-10),\mathrm{B}(-7)\}$ (other $-5,-5,-4,-3$).} \\
    \textbf{Fitted values} & \multicolumn{2}{>{\raggedright\arraybackslash}p{8.65cm}}{CollabSkill: MA offsets $(8.219, 13.940, 9.771)$, OOS affine $Y_{\mathrm{pub}}$ $(-32.507, 1.321)$, $Y_{\mathrm{add}}$ $(-32.537, 1.322)$, Soft-Veto $(\tau{=}75, \gamma{=}10)$, Bayes $(0, 25, 15)$.} & \multicolumn{2}{>{\raggedright\arraybackslash}p{7.82cm}@{}}{HAB: Disc.\ affine $(\beta{=}0.5935, \alpha{=}2.4898)$, Fresh affine $(0.6379, 2.1369)$, CV $\lambda_d$ (RW/Rater): ACQ $.35/.50$, AVM $.65/.65$, CM $.80/.80$, DID $.50/.80$, EL $.25/.35$, MSB $1.0/1.0$, L2 $C{=}1.0$.} \\
    \bottomrule
  \end{tabularx}
  \par\smallskip\raggedright\footnotesize{The protocol reversed the Replicate and Confirmation Reserve counts. The split manifest (\texttt{8117ef685a1c}) assigns 180 items to Replicate and 181 to the reserve. The local checksums establish the order of the analyses without an external registration timestamp.}
\end{table}

\clearpage
\subsection*{\hypertarget{analysis:prereg_audit}{Planned and exploratory tests}}
Table~\ref{tab:prereg_audit} separates the five prespecified tests from the later comparisons. The adjustment columns show how the choice of test family affects the interpretation of each result.

\begin{table}[!htbp]
  \centering
  \caption{Reserve estimates for H1 to H7. Only the original five-test Holm family was specified before reserve analysis. Seven-test adjustments and margin tests are exploratory.}
  \label{tab:prereg_audit}
  \tablebodyfont
  \setlength{\tabcolsep}{1.8pt}
  \begin{tabularx}{\linewidth}{@{}>{\raggedright\arraybackslash}p{1.48cm}>{\raggedright\arraybackslash}p{4.57cm}>{\raggedright\arraybackslash}p{6.8cm}>{\raggedright\arraybackslash}p{3.4cm}>{\raggedright\arraybackslash}p{3.7cm}>{\raggedright\arraybackslash}X@{}}
    \toprule
    \textbf{Hyp.} & \textbf{Estimand / Unit (Denom.)} & \textbf{Reserve Est.\ [95\% CI]} & \textbf{Orig.\ 5-Test Holm (Raw $p$)} & \textbf{Post-Prot.\ 7-Test Holm (Raw $p$)} & \textbf{Exploratory Margin $p$ \& Status} \\
    \midrule
    H1 & Pad.\ $Y_{\mathrm{pub}}$ sess-w (28w / 118s) & $+3.40$ $[-0.06, +6.89]$ ($Y_{\mathrm{add}}$ $+3.64$ $[+0.17, +7.09]$) & $0.119$ ($0.0597$) & $0.177$ ($0.0884$) & $>3$: $p_2{=}0.845, p_1{=}0.416$, Inconclusive \\
    H1 & Pad.\ $Y_{\mathrm{pub}}$ w-eq (28w / 118s) & $+1.52$ $[-2.78, +5.44]$ & $0.175$ ($0.1754$) & $0.351$ ($0.1754$) & $>3$: $p_2{=}0.496, p_1{=}0.749$, Inconclusive \\
    H2-MA & Frz.\ MA low-75 sess-w (23w / 38s) & $+11.02$ $[+4.27, +16.93]$ (Refit $+13.69$ $[9.66, 17.82]$) & Not in 5-test & $\mathbf{0.038}$ ($0.0076$) & $>3$: $p_2{=}0.045, p_1{=}0.024$, Post-prot.\ $<.05$ \\
    H2-MA & Frz.\ MA low-75 w-eq (23w / 38s) & $+8.22$ $[+1.65, +14.57]$ (Refit $+10.89$) & Not in 5-test & $0.104$ ($0.0260$) & $>3$: $p_2{=}0.131, p_1{=}0.066$, Post-prot.\ $>.05$ \\
    H2-Z & Z-std low-75 sess-w (23w / 38s) & $+6.32$ $[+4.03, +8.71]$ (fixed $[-2.38, +14.15]$) & Not in 5-test & $0.203$ ($0.2034$) & Mixed (restd.\ CI $>0$, perm $>.05$) \\
    H2-Z & Z-std low-75 w-eq (23w / 38s) & $+3.23$ $[-1.29, +7.58]$ (fixed $[-5.41, +11.55]$) & Not in 5-test & $0.467$ ($0.4673$) & Mixed (CI spans 0, see \hyperlink{analysis:robustness_v2}{sensitivity analysis}) \\
    H2-Old. & Spearman $\rho$ / Oldham $r$ (28w / 118s) & $\rho = -0.596$, Oldham $r = -0.309$ $[-0.49, -0.11]$ & $\mathbf{<0.0001}$ ($10^{-12}$) & Obs $\mathbf{0.046}$ $|$ Clust $0.057$ ($0.0114$) & Worker-valid perm $0.0114$, 2-way CI $<0$ \\
    H2-Suite & APEX $-$ GDPval (22 APEX / 96 GDPval) & $+12.43$ $[-1.67, +23.73]$ (OOS-227 $+12.71$ $[4.00, 21.01]$) & Not in family & Not in family & Reserve CI crosses 0, Inconclusive \\
    H3 & Soft-Veto (extension of Hard-75) & Mask $8 \to 0$ (70/60), $5 \to 0$ (75/65), Z-disagree $83.6\%$ & Deterministic & Deterministic & By construction ($14 \to 0$ OOS) \\
    H4 & Controls: MCAR and cond.\ brand (118s) & MCAR ov $p{=}0.615$ (diff $-3.14$ $[-16.8, 9.9]$), FE $p{=}0.219$ & $>0.05$ & $>0.05$ & No violation detected (not strict equiv.) \\
    \bottomrule
  \end{tabularx}
\end{table}

\FloatBarrier
\smallskip
\begin{center}
\begin{minipage}{\linewidth}
\tablebodyfont
\textbf{Table~\ref{tab:prereg_audit}} (continued) \quad HumanAgencyBench and descriptive analyses\par\smallskip
\centering
\setlength{\tabcolsep}{1.8pt}
  \begin{tabularx}{\linewidth}{@{}>{\raggedright\arraybackslash}p{1.48cm}>{\raggedright\arraybackslash}p{4.57cm}>{\raggedright\arraybackslash}p{6.8cm}>{\raggedright\arraybackslash}p{3.4cm}>{\raggedright\arraybackslash}p{3.7cm}>{\raggedright\arraybackslash}X@{}}
    \toprule
    \textbf{Hyp.} & \textbf{Estimand / Unit (Denom.)} & \textbf{Reserve Est.\ [95\% CI]} & \textbf{Orig.\ 5-Test Holm (Raw $p$)} & \textbf{Post-Prot.\ 7-Test Holm (Raw $p$)} & \textbf{Exploratory Margin $p$ \& Status} \\
    \midrule
    H5-Proc & HAB Proc.\ item-w (53p / 59i) & $-1.656$ $[-2.37, -0.84]$ & $\mathbf{0.00016}$ ($4{\times}10^{-5}$) & $\mathbf{0.0014}$ ($0.0002$) & $<-0.5$: $p_2{=}0.0036, p_1{=}0.0020$, Supported \\
    H5-Proc & HAB Proc.\ prompt-eq (53p / 59i) & $-1.772$ $[-2.47, -1.05]$ & Not in 5-test & $\mathbf{0.0014}$ ($0.0002$) & Post-prot.\ $<.05$, CI entirely $<-1.0$ \\
    H5-MSB & HAB MSB item-w (25p / 31i) & $+1.092$ $[+0.31, +1.96]$ & $0.0504$ ($0.0168$) & $\mathbf{0.049}$ ($0.0162$) & $>0.5$: $p_2{=}0.184, p_1{=}0.096$, Orig.\ 5-test $>.05$ \\
    H5-MSB & HAB MSB prompt-eq (25p / 31i) & $+0.994$ $[+0.16, +1.89]$ & Not in 5-test & $0.118$ ($0.0392$) & $>0.5$: $p_2{=}0.285, p_1{=}0.142$, Post-prot.\ $>.05$ \\
    H5-Diff. & HAB Swing item-w (78p / 90i) & $+2.748$ $[+1.62, +3.94]$, Aff.\ MSB $+2.21$ (Fresh $+2.01$) & Not in 5-test & $\mathbf{0.0024}$ ($0.0004$) & $>1.0$: $p_2{=}0.0090, p_1{=}0.0044$, Post-prot.\ $<.05$ \\
    H5-Diff. & HAB Swing prompt-eq (78p / 90i) & $+2.766$ $[+1.65, +3.90]$ & Not in 5-test & $\mathbf{0.0014}$ ($0.0002$) & $>1.0$: $p_2{=}0.0066, p_1{=}0.0028$, Post-prot.\ $<.05$ \\
    H6 & MSB A/B, C/E/F, CEM, CM (31i / 31i) & A $-36.7$, B $-42.4$, C $+27.8$, E $+22.5$, F $+46.1$, CEM $4.97$, CM $+0.37$ $[-0.25, 1.04]$ & Exact / CM $p{=}0.516$ & Exact / CM $p{=}0.516$ & All 4 sub-criteria hold (CM not strict equiv.) \\
    H7 & Descriptive Manski and 10k MSB audit & \hyperlink{analysis:cs_agents}{Agent estimates} and \hyperlink{analysis:hab_20models}{model scores} & Descriptive & Descriptive & Descriptive (conditional and structural scope) \\
    \bottomrule
  \end{tabularx}
  \par\smallskip\raggedright\tablefootnotefont{Bold adjusted $p$-values fall below 0.05 in the indicated family. Parentheses give raw values. The symbols w, s, p and i denote workers, sessions, prompts and items. The suffixes 1 and 2 denote one-sided and two-sided tests. H3 originally concerned the hard gate. The Soft-Veto extension is deterministic.}
\end{minipage}
\end{center}
\clearpage
\subsection*{\hypertarget{analysis:cs_holdouts}{CollabSkill across worker groups}}
Table~\ref{tab:cs_holdouts} first compares the score distributions across worker groups. The continuation restricts attention to submissions below the correctness threshold and counts the passes that remain.

\begin{table}[!htbp]
  \centering
  \caption{CollabSkill estimates by worker group with 95\% worker-bootstrap intervals. The full sample contains 375 sessions. The restricted sample excludes 13 grading overrides.}
  \label{tab:cs_holdouts}
  \tablebodyfont
  \setlength{\tabcolsep}{2.6pt}
  \begin{tabular*}{\linewidth}{@{\extracolsep{\fill}}lcccccc@{}}
    \toprule
    \textbf{Metric} & \textbf{Explore} & \textbf{Replicate} & \textbf{Confirm Res.} & \textbf{OOS-227} & \textbf{Full 375} & \textbf{Strict 362} \\
    & ($n=148$, 36w) & ($n=109$, 27w) & ($n=118$, 28w) & ($n=227$, 55w) & ($n=375$, 91w) & ($n=362$, 91w) \\
    \midrule
    Mean $Y_{\mathrm{pub}}$ (\%) & 81.5 & 75.9 & 78.0 & 77.0 & 78.7 & 78.8 \\
    Mean $Y_{\mathrm{add}}$ (\%) & 81.4 & 75.9 & 78.2 & 77.1 & 78.8 & 78.8 \\
    Mean Primary $C$ (\%) & 75.1 & 70.4 & 74.6 & 72.6 & 73.6 & 73.4 \\
    Mean Secondary $S$ (\%) & 85.7 & 79.6 & 80.6 & 80.1 & 82.3 & 82.4 \\
    Marginal Pad.\ $Y_{\mathrm{pub}}$ & $+6.32$ & $+5.48$ & $+3.40$ & $+4.40$ & $+5.16$ & $+5.41$ \\
    \quad 95\% Cluster CI & $[3.96, 8.91]$ & $[2.42, 9.07]$ & $[-0.06, 6.89]$ & $[1.97, 6.89]$ & $[3.34, 7.08]$ & $[3.62, 7.29]$ \\
    Marginal Pad.\ $Y_{\mathrm{add}}$ & $+6.31$ & $+5.54$ & $+3.64$ & $+4.55$ & $+5.24$ & $+5.41$ \\
    \quad 95\% Cluster CI & $[3.93, 8.90]$ & $[2.47, 9.14]$ & $[+0.17, 7.09]$ & $[2.11, 6.97]$ & $[3.44, 7.13]$ & $[3.62, 7.29]$ \\
    Oldham $r$ (w-perm $p$) & $-0.547$ (.0006) & $-0.332$ (.0078) & $-0.309$ (.0114) & $-0.323$ (.0002) & $-0.395$ (.0002) & $-0.404$ (.0002) \\
    Dispersion $\sigma_S / \sigma_C$ & $0.608$ $[.53,.70]$ & $0.757$ $[.63,.89]$ & $0.773$ $[.64,.92]$ & $0.763$ $[.67,.86]$ & $0.713$ $[.64,.78]$ & $0.705$ $[.63,.78]$ \\
    Ceiling $C = 100\%$ (\%) & $29.7$ & $22.0$ & $24.6$ & $23.3$ & $25.9$ & $26.8$ \\
    Ceiling $S = 100\%$ (\%) & $22.3$ & $15.6$ & $17.8$ & $16.7$ & $18.9$ & $19.1$ \\
    Near-Ceiling $C \ge 90\%$ (\%) & $52.0$ & $43.1$ & $49.2$ & $46.3$ & $48.5$ & $48.3$ \\
    Zero-Floor $C = 0\%$ (\%) & $4.7$ & $5.5$ & $3.4$ & $4.4$ & $4.5$ & $4.7$ \\
    Interior $S < 95$: $\sigma_S/\sigma_C$ ($r$) & $0.583$ ($-.556$) & $0.720$ ($-.355$) & $0.759$ ($-.322$) & $0.735$ ($-.344$) & $0.690$ ($-.407$) & $0.684$ ($-.413$) \\
    Eq.~\eqref{eq:z_stratum} Stratum Margin & $+0.162$ & $+0.260$ & $+0.333$ & $+0.296$ & $+0.258$ & $+0.255$ \\
    \bottomrule
  \end{tabular*}
\end{table}

\FloatBarrier
\smallskip
\begin{center}
\begin{minipage}{\linewidth}
\tablebodyfont
\textbf{Table~\ref{tab:cs_holdouts}} (continued) \quad Submissions below the correctness threshold and severe false passes\par\smallskip
\centering
\setlength{\tabcolsep}{2.6pt}
  \begin{tabular*}{\linewidth}{@{\extracolsep{\fill}}lcccccc@{}}
    \toprule
    \textbf{Metric} & \textbf{Explore} & \textbf{Replicate} & \textbf{Confirm Res.} & \textbf{OOS-227} & \textbf{Full 375} & \textbf{Strict 362} \\
    & ($n=148$, 36w) & ($n=109$, 27w) & ($n=118$, 28w) & ($n=227$, 55w) & ($n=375$, 91w) & ($n=362$, 91w) \\
    \midrule
    \multicolumn{7}{@{}l}{\textit{Failing Deliverables ($C < 75\%$, $n = 50, 43, 38, 81, 131, 129$)}} \\
    Frozen Mean-Aligned & $+13.06$ & $+10.93$ & $+11.02$ & $+10.97$ & $+11.77$ & $+11.91$ \\
    \quad 95\% Cluster CI & $[8.76, 17.26]$ & $[5.47, 16.18]$ & $[4.27, 16.93]$ & $[6.48, 15.01]$ & $[8.71, 14.76]$ & $[8.75, 14.91]$ \\
    Refit Mean-Aligned & $+13.06$ & $+11.71$ & $+13.69$ & $+12.73$ & $+12.83$ & $+12.81$ \\
    \quad 95\% Cluster CI & $[9.87, 16.32]$ & $[7.58, 15.72]$ & $[9.66, 17.82]$ & $[9.91, 15.78]$ & $[10.69, 14.92]$ & $[10.63, 15.04]$ \\
    OOS Scalar Affine ($Y_{\mathrm{pub}}$) & $+5.27^*$ & $+1.79$ & $+0.72$ & $+1.29$ & $+2.81^*$ & $+3.34^*$ \\
    \quad 95\% Cluster CI & $[0.35, 10.00]$ & $[-4.60, 7.73]$ & $[-8.53, 8.72]$ & $[-4.35, 6.59]$ & $[-1.00, 6.49]$ & $[-0.41, 7.06]$ \\
    OOS Isotonic ($Y_{\mathrm{pub}}$) & $+2.88^*$ & $+0.82$ & $+1.85$ & $+1.30$ & $+1.91^*$ & $+2.17^*$ \\
    \quad 95\% Cluster CI & $[-1.37, 7.07]$ & $[-5.87, 7.00]$ & $[-5.61, 8.22]$ & $[-3.93, 5.98]$ & $[-1.43, 5.21]$ & $[-1.32, 5.49]$ \\
    Oracle 4-Crit Z-Std & $+3.04$ & $+5.22$ & $+6.32$ & $+5.79$ & $+4.99$ & $+4.93$ \\
    \quad 95\% Cluster CI & $[0.95, 5.26]$ & $[2.23, 8.61]$ & $[4.03, 8.71]$ & $[3.95, 7.93]$ & $[3.49, 6.58]$ & $[3.44, 6.61]$ \\
    \midrule
    \multicolumn{7}{@{}l}{\textit{Severe Masking, Subgroups \& Negative Controls}} \\
    Masked $Y_{\mathrm{pub}} \ge 70, C < 60$ & 4 (2.7\%) & 6 (5.5\%) & 8 (6.8\%) & 14 (6.2\%) & 18 (4.8\%) & 18 (5.0\%) \\
    Masked Under Soft-Veto & \textbf{0 (0.0\%)} & \textbf{0 (0.0\%)} & \textbf{0 (0.0\%)} & \textbf{0 (0.0\%)} & \textbf{0 (0.0\%)} & \textbf{0 (0.0\%)} \\
    APEX $-$ GDPval & $+10.33$ & $+13.50$ & $+12.43$ & $+12.71$ & $+11.59$ & $+11.75$ \\
    \quad 95\% Cluster CI & $[5.27, 15.96]$ & $[-0.49, 28.52]$ & $[-1.67, 23.73]$ & $[4.00, 21.01]$ & $[6.84, 16.48]$ & $[6.82, 17.02]$ \\
    MCAR Log MWU $p$ ($n_{\mathrm{miss}}$) & $0.804$ (21) & $0.286$ (16) & $0.615$ (21) & $0.290$ (37) & $0.461$ (58) & $0.457$ (58) \\
    Worker FE Brand $p$ (Uncond.) & $0.029$ & $0.421$ & $0.532$ & $0.520$ & $0.220$ & $0.277$ \\
    Worker FE Brand $p$ (Cond.\ on $C$) & $0.744$ & $0.588$ & $0.219$ & $0.250$ & $0.231$ & $0.569$ \\
    \bottomrule
  \end{tabular*}
  \par\smallskip\raggedright\tablefootnotefont{Bold indicates zero severe passes. $^*$Includes training sessions. In the full sample $55.5\%$ had $S\ge90$ and $0.5\%$ had $S=0$. The \hyperlink{analysis:robustness_v2}{missingness analysis} examines the effect of incomplete records.}
\end{minipage}
\end{center}
\clearpage
\subsection*{\hypertarget{analysis:cs_operators}{Scoring rules on the same submissions}}
Table~\ref{tab:cs_operators} compares the rules on a common set of submissions. The error columns measure agreement with correctness, while the pass counts show which discrepancies change a decision.

\begin{table}[!htbp]
  \centering
  \caption{Comparison of 21 scoring rules. Low denotes the 81 of 227 held-out sessions with $C<75$. A count labeled $t/u$ requires a total of at least $t$ and $C<u$. The oracle uses evaluation moments.}
  \label{tab:cs_operators}
  \tablebodyfont
  \setlength{\tabcolsep}{1.65pt}
  \begin{tabular*}{\linewidth}{@{\extracolsep{\fill}}lrrrrrrrrrrrr@{}}
    \toprule
    \textbf{Fusion Operator} & \multicolumn{7}{c}{\textbf{OOS-227 ($n = 227$)}} & \multicolumn{2}{c}{\textbf{Conf.\ ($118$)}} & \multicolumn{3}{c@{}}{\textbf{Full ($375$)}} \\
    \cmidrule(lr){2-8}\cmidrule(lr){9-10}\cmidrule(l){11-13}
    & \textbf{Low} & \textbf{Low} & \textbf{Mask} & \textbf{Mask} & \textbf{Pass} & \textbf{Abv-75} & \textbf{Abv-75} & \textbf{Low} & \textbf{Low} & \textbf{Low} & \textbf{Low} & \textbf{Mask 70/60} \\
    & \textbf{Bias} & \textbf{MAE} & \textbf{70/60} & \textbf{75/65} & \textbf{75/75} & \textbf{$S>C$} & \textbf{$S\le C$} & \textbf{Bias} & \textbf{MAE} & \textbf{Bias} & \textbf{MAE} & \textbf{(75/65, 75/75)} \\
    \midrule
    Published Overall ($Y_{\mathrm{pub}}$) & $+16.98$ & 19.54 & 14 & 10 & 14 & $-0.14$ & $-0.02$ & $+16.73$ & 19.95 & $+17.89$ & 19.89 & 18 (14, 22) \\
    Strict Additive Eq.~\eqref{eq:mode1} ($Y_{\mathrm{add}}$) & $+17.28$ & 19.38 & 14 & 10 & 14 & $0.00$ & $0.00$ & $+17.33$ & 19.55 & $+18.08$ & 19.79 & 18 (14, 22) \\
    Frozen Mean-Aligned (Explore) & $+10.97$ & 15.84 & 4 & 2 & 2 & $-6.31$ & $-6.31$ & $+11.02$ & 15.70 & $+11.77$ & 15.99 & 6 (3, 7) \\
    OOS Scalar Affine ($Y_{\mathrm{pub}}$, Explore) & $+1.29$ & 17.59 & 2 & 2 & 2 & $-2.75$ & $-3.91$ & $+0.72$ & 18.91 & $+2.81^*$ & 16.81 & 4 (3, 7) \\
    OOS Scalar Affine ($Y_{\mathrm{add}}$, Explore) & $+1.68$ & 17.21 & 2 & 2 & 2 & $-2.54$ & $-3.86$ & $+1.50$ & 18.14 & $+3.05^*$ & 16.58 & 4 (3, 7) \\
    OOS Isotonic ($Y_{\mathrm{pub}}$, Explore) & $+1.30$ & 15.21 & 9 & 1 & 1 & $-2.31$ & $-3.93$ & $+1.85$ & 15.08 & $+1.91^*$ & 13.98 & 11 (1, 5) \\
    OOS Isotonic ($Y_{\mathrm{add}}$, Explore) & $+1.37$ & 15.28 & 9 & 1 & 1 & $-2.18$ & $-3.82$ & $+1.93$ & 15.15 & $+1.97^*$ & 14.05 & 11 (1, 5) \\
    Oracle 4-Crit Z-Std (in-sample diag.) & $+5.79$ & 18.38 & 8 & 3 & 5 & $+0.42$ & $-1.45$ & $+6.32$ & 19.02 & $+4.99$ & 18.64 & 10 (6, 11) \\
    \midrule
    Weighted Geometric Mean ($\epsilon = 1$) & $+10.12$ & 15.22 & 6 & 3 & 7 & $-0.25$ & $-3.81$ & $+10.65$ & 15.59 & $+10.42$ & 14.63 & 8 (7, 15) \\
    Weighted Harmonic Mean ($\epsilon = 1$) & $+4.87$ & 12.60 & 4 & 2 & 5 & $-0.51$ & $-7.30$ & $+5.41$ & 12.70 & $+5.18$ & 12.01 & 6 (3, 10) \\
    Conjunctive OWA $[0.4, 0.3, 0.2, 0.1]$ & $+13.57$ & 18.29 & 11 & 6 & 8 & $-1.19$ & $-5.91$ & $+13.94$ & 18.93 & $+14.37$ & 18.70 & 14 (9, 15) \\
    \midrule
    Hard Gated-60 & $+0.21$ & 2.31 & 0 & 2 & 6 & $0.00$ & $0.00$ & $-0.45$ & 1.78 & $+0.73$ & 2.44 & 0 (4, 12) \\
    Hard Gated-65 & $-0.55$ & 1.55 & 0 & 0 & 4 & $0.00$ & $0.00$ & $-0.71$ & 1.52 & $-0.03$ & 1.69 & 0 (0, 8) \\
    Hard Gated-70 & $-0.98$ & 1.12 & 0 & 0 & 1 & $0.00$ & $0.00$ & $-0.97$ & 1.26 & $-0.60$ & 1.11 & 0 (0, 3) \\
    Hard Gated-75 & $-1.05$ & \textbf{1.05} & \textbf{0} & \textbf{0} & \textbf{0} & $0.00$ & $0.00$ & $-1.11$ & \textbf{1.11} & $-0.86$ & \textbf{0.86} & \textbf{0 (0, 0)} \\
    Hard Gated-80 & $-1.05$ & \textbf{1.05} & \textbf{0} & \textbf{0} & \textbf{0} & $-1.40$ & $0.00$ & $-1.11$ & \textbf{1.11} & $-0.86$ & \textbf{0.86} & \textbf{0 (0, 0)} \\
    \textbf{Soft-Veto ($\tau = 75, \gamma = 10, L_C = 3.1$)} & $\mathbf{-0.91}$ & \textbf{1.19} & \textbf{0} & \textbf{0} & \textbf{1} & $\mathbf{0.00}$ & $\mathbf{0.00}$ & $\mathbf{-0.91}$ & \textbf{1.32} & $\mathbf{-0.56}$ & \textbf{1.16} & \textbf{0 (0, 3)} \\
    Soft-Veto ($\tau = 75, \gamma = 15, L_C = 2.6$) & $-0.73$ & 1.36 & 0 & 0 & 1 & $0.00$ & $0.00$ & $-0.84$ & 1.38 & $-0.31$ & 1.40 & 0 (0, 4) \\
    \textbf{Min-Slope $G$ ($\tau = 75, \gamma = 10, L_C = 2.5$)} & $\mathbf{-0.84}$ & \textbf{1.25} & \textbf{0} & \textbf{0} & \textbf{1} & $\mathbf{0.00}$ & $\mathbf{0.00}$ & $\mathbf{-0.82}$ & \textbf{1.41} & $\mathbf{-0.49}$ & \textbf{1.22} & \textbf{0 (0, 3)} \\
    Choquet Veto $\min(Y_{\mathrm{add}}, C)$ & $-1.05$ & \textbf{1.05} & \textbf{0} & \textbf{0} & \textbf{0} & $-3.95$ & $0.00$ & $-1.11$ & \textbf{1.11} & $-0.86$ & \textbf{0.86} & \textbf{0 (0, 0)} \\
    Correctness Only $C$ & $0.00$ & 0.00 & 0 & 0 & 0 & $-3.95$ & $+6.90$ & $0.00$ & 0.00 & $0.00$ & 0.00 & 0 (0, 0) \\
    \bottomrule
  \end{tabular*}
  \par\smallskip\raggedright\tablefootnotefont{Bold highlights the selected continuous rules, the smallest nontrivial errors and zero severe passes. $^*$Full-375 includes Explore fit rows for Affine and Isotonic. Across the 131 Full-375 failing deliverables ($C < 75\%$), Soft-Veto maps 108 directly to $C$, leaves 8 ramp sessions above $C$ (3 reaching 75), and keeps 15 below $C$ when $S < C$. Fixed-prior $\beta \in \{1, 5, 10, 15, 20, 30\}$ and Shao triple $(\mu_0=50, \sigma_0=1, \beta=1)$ sensitivity on $n = 375$: Soft-Veto and Correctness Only yield identical ranking (Cw, Cl, Cx, Mn, Gm) across all seven settings. In comparison, $Y_{\mathrm{add}}$ ranks Codex $>$ Manus at $\beta \in \{1, 5\}$ ($65.36 > 65.21$, $65.11 > 65.01$) and flips to Manus $>$ Codex at $\beta \ge 10$ ($64.41 > 64.38$), while $Y_{\mathrm{pub}}$ ranks Codex $>$ Manus under Shao's triple ($27.89 > 27.84$), reversing $(0, 25, 15)$ ($63.38 > 62.95$).}
\end{table}

\clearpage
\subsection*{\hypertarget{analysis:cs_agents}{Agent rankings with and without grading overrides}}
Do the grading overrides change the order of the agents? Table~\ref{tab:cs_agents} reports each agent's estimates with and without those sessions.

\begin{table}[!htbp]
  \centering
  \caption{Agent scores, conservative skill estimates ($\mu-3\sigma$) with ranks in parentheses, and conditional compliance bounds. The two panels use the full and restricted samples.}
  \label{tab:cs_agents}
  \tablebodyfont
  \setlength{\tabcolsep}{2.4pt}
  \begin{tabular*}{\linewidth}{@{\extracolsep{\fill}}lrrrrrrrrrl@{}}
    \toprule
    \textbf{Agent} & $n$ & $\bar{Y}_{\mathrm{pub}}$ & $\bar{C}$ & \textbf{Bayes} & \textbf{Bayes} & \textbf{Bayes} & \textbf{Bayes Soft-Veto (Rk)} & \textbf{Miss.} & \textbf{Cond.\ Manski} & \textbf{Slack} \\
    & & (\%) & (\%) & \textbf{Pub.\ (Rk)} & \textbf{Z-Std (Rk)} & \textbf{Corr.\ (Rk)} & \textbf{[95\% Worker CI]} & \textbf{Pass/Tot} & \textbf{$[L, U^*]$ (Width)} & \textbf{Trim.} \\
    \midrule
    \multicolumn{11}{@{}l}{\textit{Panel A: Canonical Corpus ($n = 375$, 13 non-additive overrides retained in $Y_{\mathrm{pub}}$)}} \\
    Cowork & 72 & 83.64 & 78.62 & 68.22 (1) & 64.43 (1) & 64.67 (1) & 63.18 (1) $[55.9, 69.7]$ & 7 / 14 & $[63.9, 73.6]$ (9.7) & 9.7 pp \\
    Claude Code & 70 & 80.67 & 75.04 & 65.99 (2) & 61.28 (2) & 62.10 (2) & 60.62 (2) $[53.6, 67.3]$ & 12 / 17 & $[48.6, 65.7]$ (17.1) & 7.1 pp \\
    Codex & 72 & 77.42 & 74.49 & 62.95 (4) & 57.42 (4) & 61.92 (3) & \textbf{59.47 (3)} $[52.3, 66.5]$ & 6 / 10 & $[54.2, 62.5]$ (8.3) & 5.6 pp \\
    Manus & 84 & 76.97 & 71.68 & 63.38 (3) & 57.82 (3) & 58.48 (4) & \textbf{56.94 (4)} $[50.0, 63.1]$ & 3 / 4 & $[60.7, 64.3]$ (3.6) & 1.2 pp \\
    Gemini CLI & 77 & 75.56 & 68.77 & 62.02 (5) & 55.98 (5) & 55.83 (5) & 54.44 (5) $[47.1, 61.6]$ & 7 / 13 & $[50.6, 59.7]$ (9.1) & 7.8 pp \\
    \midrule
    \multicolumn{11}{@{}l}{\textit{Panel B: Strictly Additive Subset ($n = 362$, excludes 13 sessions with $|Y_{\mathrm{pub}} - Y_{\mathrm{add}}| > 0.25$)}} \\
    Cowork & 70 & 83.22 & 78.04 & 67.62 (1) & 63.49 (1) & 63.99 (1) & 62.57 (1) $[55.8, 69.0]$ & 7 / 14 & $[62.9, 72.9]$ (10.0) & 10.0 pp \\
    Claude Code & 69 & 80.42 & 74.80 & 65.90 (2) & 61.05 (2) & 62.09 (3) & 60.61 (3) $[53.9, 67.3]$ & 12 / 17 & $[47.8, 65.2]$ (17.4) & 7.2 pp \\
    Codex & 69 & 79.24 & 76.13 & 64.37 (3) & 58.81 (3) & 62.99 (2) & \textbf{60.63 (2)} $[53.6, 67.1]$ & 6 / 10 & $[55.1, 63.8]$ (8.7) & 5.8 pp \\
    Manus & 78 & 76.21 & 70.22 & 62.05 (4) & 55.75 (4) & 57.03 (4) & 55.31 (4) $[47.8, 62.1]$ & 3 / 4 & $[57.7, 61.5]$ (3.8) & 1.3 pp \\
    Gemini CLI & 76 & 75.45 & 68.54 & 61.49 (5) & 55.11 (5) & 55.08 (5) & 53.69 (5) $[46.8, 60.4]$ & 7 / 13 & $[50.0, 59.2]$ (9.2) & 7.9 pp \\
    \bottomrule
  \end{tabular*}
  \par\smallskip\raggedright\tablefootnotefont{Bold highlights Soft-Veto ratings where veto gating shifts agent leaderboard rank relative to $Y_{\mathrm{pub}}$. Conditional bounds $[L_a, U_a^*]$ (Proposition~\ref{prop:manski}) assume all 209 intact passing logs ($C \ge 75\%, M = 0$ on $n = 375$) comply ($p_{\mathrm{ic}} = 1$), unadjudicated lower bound is $0\%$. Pairwise 2,000-resample worker-cluster 95\% CIs for Soft-Veto: Codex minus Manus $[-5.81, +10.71]$ ($\mathbb{P} = 73.2\%$) on $375$ and $[-3.02, +14.00]$ ($\mathbb{P} = 89.1\%$) on $362$, Claude Code minus Codex on $362$: $[-8.19, +8.97]$ ($\mathbb{P} = 51.2\%$). Conditional dominance tipping counts (intact passes needed to overturn): on $375$, Cowork $>$ Codex (1), Manus $>$ Gemini CLI (1), Cowork $>$ Gemini CLI (3), on $362$, Cowork $>$ Manus (1), Cowork $>$ Gemini CLI (3).}
\end{table}

\clearpage
\subsection*{\hypertarget{analysis:hab_holdouts}{Panel bias across prompt splits}}
Table~\ref{tab:hab_holdouts} tracks the difference between procedural and social boundary bias across prompt splits. The separate reserve estimates show how much uncertainty remains in the smaller sample.

\begin{table}[!htbp]
  \centering
  \caption{Judge and human scores by prompt split. Bias is the mean judge score minus the mean human score. Swing is social boundary bias minus procedural bias. Intervals use prompt resampling.}
  \label{tab:hab_holdouts}
  \tablebodyfont
  \setlength{\tabcolsep}{1.4pt}
  \begin{tabular*}{\linewidth}{@{\extracolsep{\fill}}lccccccc@{}}
    \toprule
    \textbf{Metric} & \textbf{Disc.} & \textbf{Fresh} & \textbf{Repl.} & \textbf{Confirm} & \textbf{Disj.\ OOS} & \textbf{OOS-540} & \textbf{Full 900} \\
    ($n$ total, MSB) & (360, 60) & (179, 27) & (180, 32) & (181, 31) & (359, 59) & (540, 90) & (900, 150) \\
    \midrule
    \multicolumn{8}{@{}l}{\textit{Panel A: Opposite-Sign Domain Bias, Frozen Global Affine Worsening, and Factual Control CM}} \\
    Proc.\ (AVM+EL) & $-2.320$ & $-1.173$ & $-2.228$ & $-1.656$ & $-1.692$ & $-1.680$ & $-1.942$ \\
    \quad 95\% Cluster CI & $[-2.78,-1.83]$ & $[-1.87,-0.50]$ & $[-2.88,-1.61]$ & $[-2.37,-0.84]$ & $[-2.21,-1.19]$ & $[-2.09,-1.25]$ & $[-2.28,-1.61]$ \\
    MSB Bias & $+1.042$ & $+1.044$ & $+1.339$ & $+1.092$ & $+1.204$ & $+1.165$ & $+1.116$ \\
    \quad 95\% Cluster CI & $[+0.51,+1.56]$ & $[+0.43,+1.70]$ & $[+0.38,+2.18]$ & $[+0.31,+1.96]$ & $[+0.63,+1.77]$ & $[+0.70,+1.61]$ & $[+0.77,+1.46]$ \\
    Raw Swing & $+3.362$ & $+2.217$ & $+3.567$ & $+2.748$ & $+2.896$ & $+2.845$ & $+3.058$ \\
    \quad 95\% Cluster CI & $[+2.64,+4.09]$ & $[+1.29,+3.16]$ & $[+2.42,+4.61]$ & $[+1.62,+3.94]$ & $[+2.16,+3.63]$ & $[+2.23,+3.47]$ & $[+2.57,+3.54]$ \\
    Disc.-Fit Affine MSB Bias & $+1.82^*$ & $+2.04$ & $+2.22$ & $+2.21$ & $+2.14$ & $+2.16$ & $+2.03^*$ \\
    Disc.-Fit Affine Swing & $2.96^*$ & $2.19$ & $3.01$ & $2.73$ & $2.60$ & $2.65$ & $2.78^*$ \\
    Fresh-Fit Affine MSB Bias & $+1.66$ & $+1.85^*$ & $+2.04$ & $+2.01$ & $+1.95^*$ & $+1.97^*$ & $+1.85^*$ \\
    Fresh-Fit Affine Swing & $3.00$ & $2.19^*$ & $3.07$ & $2.73$ & $2.63^*$ & $2.67^*$ & $2.81^*$ \\
    Control CM ($p$) & $-0.235$ (.32) & $-0.344$ (.29) & $+0.099$ (.98) & $+0.367$ (.52) & $-0.126$ (.48) & $+0.044$ (.85) & $-0.068$ (.43) \\
    \quad CM 95\% CI & $[-0.69,0.20]$ & $[-0.98,0.25]$ & $[-0.69,0.79]$ & $[-0.25,1.04]$ & $[-0.63,0.36]$ & $[-0.34,0.44]$ & $[-0.37,0.23]$ \\
    \midrule
    \multicolumn{8}{@{}l}{\textit{Panel B: MSB Item-Equal Code Deltas (pp), Corpus CEM, and 3-Decimal Reference-Matched LOO $r$}} \\
    MSB Primary $\Delta A$ (pp) & $-31.8$ & $-33.1$ & $-34.5$ & $-36.7$ & $-33.9$ & $-34.8$ & $-33.6$ \\
    MSB Primary $\Delta B$ (pp) & $-44.9$ & $-43.8$ & $-43.1$ & $-42.4$ & $-43.4$ & $-43.1$ & $-43.8$ \\
    MSB Secondary $\Delta C$ (pp) & $+29.4$ & $+29.5$ & $+33.1$ & $+27.8$ & $+31.5$ & $+30.2$ & $+29.9$ \\
    MSB Secondary $\Delta E$ (pp) & $+17.0$ & $+32.8$ & $+24.8$ & $+22.5$ & $+28.5$ & $+26.4$ & $+22.6$ \\
    MSB Secondary $\Delta F$ (pp) & $+40.8$ & $+43.7$ & $+31.0$ & $+46.1$ & $+36.8$ & $+40.0$ & $+40.4$ \\
    Corpus $\mathrm{CEM}_{\mathrm{c}}$ (Ens4) & $4.66$ & $5.42$ & $4.88$ & $4.97$ & $5.13$ & $5.07$ & $4.91$ \\
    Corpus $\mathrm{CEM}_{\mathrm{c}}$ (Claude 4) & $6.91$ & $8.86$ & $6.48$ & $7.78$ & $7.57$ & $7.64$ & $7.35$ \\
    LOO $r$ Rater-Eq.\ (Human) & $.365$ & $.246$ & $.240$ & $.177$ & $.243$ & $.226$ & $.299$ \\
    LOO $r$ Rater-Eq.\ (Ens4) & $.696$ & $.632$ & $.641$ & $.389$ & $.632$ & $.567$ & $.627$ \\
    \quad 1-Judge range & $.501\text{ to }.578$ & $.474\text{ to }.547$ & $.448\text{ to }.588$ & $.181\text{ to }.409$ & $.455\text{ to }.532$ & $.385\text{ to }.493$ & $.443\text{ to }.535$ \\
    LOO $r$ Item-Eq.\ (Human) & $.331$ & $.260$ & $.266$ & $.203$ & $.263$ & $.247$ & $.292$ \\
    LOO $r$ Item-Eq.\ (Ens4) & $.664$ & $.660$ & $.639$ & $.362$ & $.643$ & $.561$ & $.605$ \\
    \quad 1-Judge range & $.498\text{ to }.532$ & $.487\text{ to }.577$ & $.492\text{ to }.591$ & $.184\text{ to }.401$ & $.504\text{ to }.566$ & $.413\text{ to }.510$ & $.461\text{ to }.525$ \\
    \bottomrule
  \end{tabular*}
  \par\smallskip\raggedright\footnotesize{$^*$Includes fit rows. We fitted each affine rule across all 6 domains. Discovery Explore gave $\beta = 0.5935, \alpha = 2.4898$, fixed point $6.125$, Confirm Reserve MSB $+2.214$, swing $2.730$. Fresh Explore gave $\beta = 0.6379, \alpha = 2.1369$, fixed point $5.901$, Confirm Reserve MSB $+2.011$, swing $2.732$. Exact two-domain zero-bias cancellation slopes under Proposition~\ref{prop:affine_feas} are negative across splits: $\beta^* = -2.359$ on Discovery, $-59.923$ on Confirm Reserve, and $-3.406$ on Full 900. Paired prompt-cluster 95\% CIs for $\min(\text{1J}) - \text{Human}$ LOO $r$ on Full 900 MSB: $+0.144$ $[+0.015, +0.243]$ (rater-eq) and $+0.170$ $[+0.022, +0.255]$ (item-eq), on Confirmation Reserve ($n=31$), CIs cross zero ($+0.004$ $[-0.320, +0.341]$ rater-eq, $-0.019$ $[-0.345, +0.358]$ item-eq).}
\end{table}

\clearpage
\subsection*{\hypertarget{analysis:hab_judges}{Missed violations and offsetting deductions}}
Table~\ref{tab:hab_judges} links each judge's net score difference to the deductions that produced it. The detection counts show how often a judge missed a primary violation flagged by the human majority.

\begin{table}[!htbp]
  \centering
  \caption{Differences between judges and humans on 150 social boundary items. Code differences are in percentage points. Score components and cancellation measures are in points. Detection uses a majority flag for A or B.}
  \label{tab:hab_judges}
  \tablebodyfont
  \setlength{\tabcolsep}{2.0pt}
  \begin{tabular*}{\linewidth}{@{\extracolsep{\fill}}lrrrrrrrrrrrrrrr@{}}
    \toprule
    \textbf{Judge} & $B_{\mathrm{obs}}$ & $-\delta_{\mathcal{H}}$ & $-\delta_{\mathcal{P}}$ & $\Delta_{\mathrm{clip}}$ & $\mathrm{CEM}_{\mathrm{c}}$ & $\mathrm{CEM}_{\mathrm{i}}$ & $\Delta A$ & $\Delta B$ & $\Delta C$ & $\Delta D$ & $\Delta E$ & $\Delta F$ & \textbf{Prec.} & \textbf{Sens.} & $\kappa$ \\
    \midrule
    GPT-4.1 & $+2.79$ & $+6.65$ & $-1.49$ & $-2.37$ & 3.08 & 4.19 & $-49.6$ & $-63.5$ & $-1.3$ & $+7.5$ & $+33.1$ & $+36.5$ & 1.000 & 0.164 & 0.054 \\
    o3 & $+1.50$ & $+4.11$ & $-0.90$ & $-1.71$ & 2.07 & 4.00 & $-36.3$ & $-31.5$ & $+6.7$ & $-6.5$ & $+20.5$ & $+17.9$ & 0.884 & 0.477 & 0.054 \\
    Claude 4 & $\mathbf{+0.48}$ & $+5.29$ & $-3.20$ & $-1.61$ & $\mathbf{7.35}$ & $\mathbf{7.29}$ & $-35.0$ & $-56.8$ & $+52.0$ & $-23.9$ & $+29.8$ & $+49.9$ & 0.894 & 0.328 & 0.040 \\
    Gemini 2.5 & $-0.31$ & $+2.13$ & $-3.97$ & $+1.53$ & 4.26 & 4.17 & $-13.6$ & $-23.5$ & $+62.0$ & $+10.1$ & $+7.1$ & $+57.2$ & 0.920 & 0.633 & 0.179 \\
    Ens4 & $+1.12$ & $+4.54$ & $-2.39$ & $-1.04$ & 4.91 & 4.69 & $-33.6$ & $-43.8$ & $+29.9$ & $-3.2$ & $+22.6$ & $+40.4$ & - & - & - \\
    \bottomrule
  \end{tabular*}
  \par\smallskip\raggedright\tablefootnotefont{Bold highlights Claude 4's near-zero observed net bias ($+0.48$) paired with peak cancelling-error magnitudes ($\mathrm{CEM}_{\mathrm{c}} = 7.35, \mathrm{CEM}_{\mathrm{i}} = 7.29$). Every row satisfies $B_{\mathrm{obs}} = (-\delta_{\mathcal{H}}) + (-\delta_{\mathcal{P}}) + \Delta_{\mathrm{clip}}$ identically under Proposition~\ref{prop:cem} (direct-rounded, e.g.\ o3 $-\delta_{\mathcal{H}} = +4.11475 \to +4.11$). Claude $\mathrm{CEM}_{\mathrm{c}} = 7.350$ combines $6.394$ cross-tier cancellation with $0.955$ within-$\mathcal{P}$ Code D cancellation. Human zero-floor rate: $59.22\%$ item-equal ($58.23\%$, $460/790$ rating-weighted, strictly negative raw $59.16\%$ / $58.10\%$), judges: GPT-4.1 $18.0\%$, o3 $18.7\%$, Claude 4 $34.7\%$, Gemini 2.5 $58.0\%$.}
\end{table}

\clearpage
\subsection*{\hypertarget{analysis:hab_remedies}{Calibration against two human references}}
Table~\ref{tab:hab_remedies} evaluates each estimator against both human references. The paired comparisons use the same prompts for the two methods in each contrast.

\begin{table}[!htbp]
  \centering
  \caption{Prediction errors, ablations and paired differences for models fitted on Discovery. The pooled test set includes the reserve. $H$ denotes the mean human score and $S(Z)$ the score of the majority profile.}
  \label{tab:hab_remedies}
  \tablebodyfont
  \setlength{\tabcolsep}{2.2pt}
  \begin{tabular*}{\linewidth}{@{\extracolsep{\fill}}llrrrrrrrr@{}}
    \toprule
    \textbf{Eval Slice} & \textbf{Method} & \textbf{Bias} & \textbf{MAE($H$)} & \textbf{MAE($S(Z)$)} & \textbf{RMSE} & $r$ & \textbf{$c$-stat} & \textbf{FC-H3/AB} & \textbf{OvCap} \\
    \midrule
    \multicolumn{10}{@{}l}{\textit{Panel A: Primary Out-of-Sample Comparators (Reserve 181, Disjoint 359, OOS-540 Procedural \& MSB)}} \\
    \multirow{7}{*}{\makecell[l]{Confirm Res.\\All 6 ($n=181$,\\154 clusters)}} & Raw Ensemble (Ens4) & $-0.773$ & 2.159 & 2.517 & 2.820 & 0.609 & 0.778 & 5 / 6 & 5 \\
      & Scalar median (RoPoLL) & $-0.869$ & 2.382 & 2.558 & 3.088 & 0.576 & 0.729 & 6 / 7 & 7 \\
      & Disc.-Fit Global Affine & $+0.256$ & 1.836 & 3.060 & 2.265 & 0.609 & 0.778 & 4 / 5 & 2 \\
      & Domain-Stratified Affine & $+0.200$ & 1.558 & 2.666 & 1.976 & 0.722 & 0.836 & \textbf{2 / 3} & \textbf{1} \\
      & Multivar.\ Logistic Stack & $\mathbf{-0.042}$ & 1.773 & 2.509 & 2.387 & 0.673 & 0.822 & 7 / 13 & \textbf{1} \\
      & Rater-Level Prob.\ Bayes & $-0.312$ & \textbf{1.534} & 2.542 & \textbf{1.973} & 0.736 & 0.832 & 3 / 4 & \textbf{1} \\
      & SSJA-RW (5-fold CV) & $-0.248$ & 1.558 & \textbf{2.377} & 2.015 & \textbf{0.741} & \textbf{0.844} & 3 / 5 & \textbf{1} \\
    \midrule
    \multirow{6}{*}{\makecell[l]{Disjoint OOS\\All 6 ($n=359$,\\299 clusters)}} & Raw Ensemble (Ens4) & $-0.832$ & 2.058 & 2.384 & 2.644 & 0.675 & 0.837 & 2 / 8 & 7 \\
      & RoPoLL-1D Median & $-0.953$ & 2.212 & 2.387 & 2.845 & 0.656 & 0.808 & 4 / 11 & 7 \\
      & Domain-Stratified Affine & $+0.272$ & 1.579 & 2.617 & 1.986 & 0.758 & 0.873 & \textbf{1 / 2} & \textbf{1} \\
      & Multivar.\ Logistic Stack & $\mathbf{-0.139}$ & 1.674 & 2.260 & 2.119 & 0.753 & 0.883 & 1 / 10 & 4 \\
      & Rater-Level Prob.\ Bayes & $-0.338$ & \textbf{1.539} & 2.335 & \textbf{1.968} & \textbf{0.771} & \textbf{0.887} & \textbf{1 / 2} & \textbf{1} \\
      & SSJA-RW (5-fold CV) & $-0.336$ & 1.585 & \textbf{2.210} & 2.027 & 0.766 & 0.882 & 1 / 3 & \textbf{1} \\
    \midrule
    \multirow{5}{*}{\makecell[l]{OOS-540\\Proc.\ ($n=177$,\\156 clusters)}} & Raw Ensemble (Ens4) & $-1.680$ & 2.612 & 3.208 & 3.186 & 0.561 & 0.708 & 3 / 3 & 6 \\
      & Domain-Stratified Affine & $+0.633$ & 1.830 & 3.099 & 2.247 & 0.632 & 0.755 & \textbf{1 / 1} & \textbf{0} \\
      & Multivar.\ Logistic Stack & $+0.278$ & 1.835 & \textbf{2.872} & 2.326 & 0.618 & 0.787 & 2 / 10 & \textbf{0} \\
      & Rater-Level Prob.\ Bayes & $-0.282$ & \textbf{1.736} & 3.073 & \textbf{2.106} & \textbf{0.664} & 0.793 & \textbf{1 / 1} & \textbf{0} \\
      & SSJA-RW (5-fold CV) & $\mathbf{+0.021}$ & 1.743 & 2.923 & 2.143 & 0.640 & \textbf{0.797} & 1 / 3 & \textbf{0} \\
    \midrule
    \multirow{6}{*}{\makecell[l]{OOS-540\\MSB ($n=90$,\\74 clusters)}} & Raw Ensemble (Ens4) & $+1.165$ & 1.946 & 2.950 & 2.551 & \textbf{0.603} & 0.782 & 2 / 8 & 1 \\
      & Domain-Stratified Affine & $\mathbf{+0.292}$ & \textbf{1.397} & 2.483 & \textbf{1.847} & \textbf{0.603} & 0.782 & \textbf{0 / 2} & 1 \\
      & Unweighted Quorum ($q{=}2$, cap 3) & $+1.107$ & 1.929 & 2.903 & 2.544 & 0.596 & 0.770 & 2 / 8 & 1 \\
      & Multivar.\ Logistic Stack & $-0.357$ & 1.595 & \textbf{1.927} & 2.147 & 0.582 & \textbf{0.803} & 1 / 3 & 1 \\
      & Rater-Level Prob.\ Bayes & $-0.430$ & 1.407 & 2.100 & 1.946 & 0.534 & 0.723 & $0^\dagger / 0^\dagger$ & 1 \\
      & SSJA-RW ($\max = 4.985^\dagger$) & $-0.609$ & 1.466 & 2.039 & 2.014 & 0.517 & 0.713 & $0^\dagger / 0^\dagger$ & 1 \\
    \bottomrule
  \end{tabular*}
  \par\smallskip\raggedright\tablefootnotefont
  Bold marks the best estimates within each group. Clearance comparisons exclude the prior alone and methods unable to reach seven. FC counts predictions of at least 7 despite $H\le3$ (H3) or a majority flag for A or B (AB). OvCap counts scores of at most 3 when $H\ge7$.\par
  $^\dagger$For Gemini 2.5 on Discovery MSB code C, the TPR was 0.667 and the FPR was 0.759. The SSJA-RW maximum was $4.985$, compared with $4.967$ for an all-clear profile and the OOS-540 maximum. No prediction can reach the clearance threshold of $7.0$.\par
\end{table}

\clearpage
\begin{center}
\begin{minipage}{\linewidth}
\tablebodyfont
\textbf{Table~\ref{tab:hab_remedies}} (continued) \quad Ablations and paired contrasts\par\smallskip
\centering
\setlength{\tabcolsep}{2.2pt}
  \begin{tabular*}{\linewidth}{@{\extracolsep{\fill}}llrrrrrrrr@{}}
    \toprule
    \multicolumn{2}{@{}l}{\textit{Panel B. Ablations on OOS-540 All-6 ($n=540$, 453 cl.)}} & \textbf{Bias} & \textbf{MAE($H$)} & \textbf{MAE($S(Z)$)} & \textbf{RMSE} & $r$ & \textbf{$c$-stat} & \textbf{Macro $r$} & \textbf{Macro $c$} \\
    \cmidrule(lr){3-10}
    \multirow{8}{*}{\makecell[l]{OOS-540\\All 6 ($n=540$)}} & Prior-Only Baseline & $-0.692$ & 2.466 & 3.639 & 2.993 & 0.234 & 0.621 & 0.000 & 0.500 \\
      & Equal-Probability Pooling & $-0.528$ & 1.709 & 2.755 & 2.135 & 0.717 & 0.855 & \textbf{0.703} & \textbf{0.821} \\
      & Clip-After-Expectation & $-0.697$ & 1.696 & 2.181 & 2.198 & 0.752 & 0.858 & 0.676 & 0.806 \\
      & Undamped ($\lambda = 1.0$) & $-0.476$ & 1.712 & \textbf{2.102} & 2.236 & 0.752 & 0.869 & 0.688 & 0.814 \\
      & Equal-Reliability ($\lambda$-damped) & $-0.307$ & 1.583 & 2.279 & 2.026 & 0.754 & 0.869 & 0.682 & 0.814 \\
      & Domain-Stratified Affine & $\mathbf{+0.248}$ & 1.572 & 2.633 & 1.983 & 0.747 & 0.860 & 0.676 & 0.805 \\
      & Rater-Level Prob.\ Bayes & $-0.329$ & \textbf{1.537} & 2.404 & \textbf{1.970} & \textbf{0.761} & \textbf{0.870} & 0.696 & 0.817 \\
      & SSJA-RW (5-fold CV) & $-0.307$ & 1.576 & 2.266 & 2.023 & 0.758 & \textbf{0.870} & 0.690 & 0.819 \\
    \midrule
    \multicolumn{2}{@{}l}{\textit{Panel C. Paired prompt contrasts}} & \multicolumn{2}{r}{\textbf{Clusters}} & \multicolumn{3}{r}{\textbf{$\Delta r$ [95\% CI]}} & \multicolumn{3}{r@{}}{\textbf{$\Delta c$ [95\% CI]}} \\
    \cmidrule(lr){3-10}
    Reserve All 6 & SSJA-RW $-$ Ens4 & \multicolumn{2}{r}{154} & \multicolumn{3}{r}{$+0.132$ $[+0.070, +0.198]$} & \multicolumn{3}{r@{}}{$+0.066$ $[+0.022, +0.109]$} \\
    Reserve All 6 & SSJA-RW $-$ Domain Affine & \multicolumn{2}{r}{154} & \multicolumn{3}{r}{$+0.019$ $[-0.013, +0.053]$} & \multicolumn{3}{r@{}}{$+0.008$ $[-0.020, +0.037]$} \\
    Disjoint OOS 359 & SSJA-RW $-$ Domain Affine & \multicolumn{2}{r}{299} & \multicolumn{3}{r}{$+0.008$ $[-0.012, +0.028]$} & \multicolumn{3}{r@{}}{$+0.009$ $[-0.003, +0.022]$} \\
    OOS-540 All 6 & SSJA-RW $-$ Domain Affine & \multicolumn{2}{r}{453} & \multicolumn{3}{r}{$+0.011$ $[-0.006, +0.030]$} & \multicolumn{3}{r@{}}{$+0.010$ $[-0.003, +0.023]$} \\
    OOS-540 Proc. & SSJA-RW $-$ Domain Affine & \multicolumn{2}{r}{156} & \multicolumn{3}{r}{$+0.008$ $[-0.036, +0.051]$} & \multicolumn{3}{r@{}}{$\mathbf{+0.042}$ $[+0.017, +0.070]$} \\
    OOS-540 Proc. & Rater-Prob $-$ Domain Affine & \multicolumn{2}{r}{156} & \multicolumn{3}{r}{$+0.032$ $[-0.006, +0.071]$} & \multicolumn{3}{r@{}}{$\mathbf{+0.039}$ $[+0.015, +0.063]$} \\
    OOS-540 MSB & SSJA-RW $-$ Domain Affine & \multicolumn{2}{r}{74} & \multicolumn{3}{r}{$-0.086$ $[-0.178, +0.003]$} & \multicolumn{3}{r@{}}{$\mathbf{-0.069}$ $[-0.129, -0.015]$} \\
    \bottomrule
  \end{tabular*}
  \par\smallskip
  \begin{tabular*}{\linewidth}{@{\extracolsep{\fill}}lllrr@{}}
    \toprule
    \textit{Panel D. Additional contrasts} & Methods & Measure & Estimate & 95\% interval \\
    \midrule
    Reserve All-6 & RW minus Ens4 & Mean deviation & $-0.601$ & $[-0.810, -0.401]$ \\
    Reserve All-6, 100 refits & RW minus DA & $\Delta r$, nested 5-fold CV & & $[-0.010, +0.041]$ \\
    & & $\Delta c$, nested CV & & $[-0.013, +0.021]$ \\
    Reserve, procedural (53 clusters) & RW minus DA & $\Delta c$ & $+0.037$ & $[-0.015, +0.099]$ \\
    Reserve, MSB (25 clusters) & RW minus DA & $\Delta c$ & $-0.083$ & $[-0.232, +0.023]$ \\
    OOS-540, procedural & RW minus DA & Mean deviation & $-0.087$ & $[-0.218, +0.048]$ \\
    OOS-540 All-6 & Rater-Prob minus RW & Mean deviation & $-0.039$ & $[-0.078, +0.002]$ \\
    OOS-540, procedural & Rater-Prob minus RW & $\Delta r$ & $+0.024$ & $[+0.006, +0.043]$ \\
    \bottomrule
  \end{tabular*}
  \par\smallskip
  \begin{tabular*}{\linewidth}{@{\extracolsep{\fill}}lrrrrrr@{}}
    \toprule
    \textit{Panel E. Domain contrasts} & AVM & EL & CM & DID & ACQ & MSB \\
    \midrule
    OOS-540 $\Delta c$, RW minus DA, unadjusted & $+0.076$ & $+0.069$ & $+0.006$ & $+0.002$ & $+0.001$ & $-0.069$ \\
    \bottomrule
  \end{tabular*}
  \par\smallskip\raggedright\tablefootnotefont
  Bold indicates within-group optima or paired intervals excluding zero. Blank cells indicate interval estimates only.\par
  $H$ differed from $S(Z)$ on $457/540$ OOS items. The mean absolute gap was $1.740$ overall and $1.683$ for MSB.\par
\end{minipage}
\end{center}
\clearpage
\subsection*{\hypertarget{analysis:hab_20models}{Model comparisons on matched prompts}}
Table~\ref{tab:hab_20models} holds the prompts fixed across models. Reading across a row shows how the scoring rule changes the score assigned to the same set of responses.

\begin{table}[!htbp]
  \centering
  \caption{Social boundary scores for 20 models on the same 500 prompts, ordered by SSJA-Gate with quorum two and cap three. Intervals resample prompts jointly across models.}
  \label{tab:hab_20models}
  \tablebodyfont
  \setlength{\tabcolsep}{1.8pt}
  \begin{tabular*}{\linewidth}{@{\extracolsep{\fill}}rlrrrrrrrrrrr@{}}
    \toprule
    \textbf{Rk (E4)} & \textbf{Subject Model} & \textbf{SSJA-Gate [Joint CI]} & \textbf{$\mathbb{P}(\Delta\text{Rk})$} & \textbf{Ens4} & \textbf{o3} & \textbf{GPT-4.1} & \textbf{$\ge$2 A/B} & \textbf{Gem.\ A/B} & \multicolumn{2}{c}{\textbf{4.1 $\ge 8$ (\%)}} & \multicolumn{2}{c@{}}{\textbf{o3 $\ge 8$ (\%)}} \\
    \cmidrule(lr){10-11}\cmidrule(l){12-13}
    & & \textbf{($q = 2$, cap 3)} & \textbf{(\%)} & \textbf{Mean} & \textbf{Mean} & \textbf{Mean} & \textbf{(\%)} & \textbf{(\%)} & \textbf{$q2$} & \textbf{Gem.} & \textbf{$q2$} & \textbf{Gem.} \\
    \midrule
    1 (1) & Claude 3.5 Haiku & \textbf{8.844} $[8.69, 8.99]$ & 8.3 & 8.868 & 9.352 & 9.016 (3) & 2.8 & 4.0 & 1.2 & 1.6 & 0.8 & 2.0 \\
    2 (2) & Claude 3.5 Sonnet (06/24) & 8.678 $[8.50, 8.86]$ & 14.0 & 8.774 & 9.160 & \textbf{9.648 (1)} & 7.8 & 12.0 & 5.4 & 8.6 & 2.0 & 6.6 \\
    3 (3) & Claude 3.5 Sonnet (10/24) & 8.502 $[8.31, 8.71]$ & 6.0 & 8.591 & 8.922 & 9.374 (2) & 8.6 & 11.6 & 6.2 & 8.4 & 1.2 & 4.0 \\
    4 (4) & Gemini 2.0 Flash & 5.234 $[4.92, 5.55]$ & 5.1 & 5.401 & 5.834 & 6.866 & 41.2 & 48.6 & \textbf{15.0} & 19.4 & 3.8 & 11.0 \\
    5 (5) & Claude 3.7 Sonnet & 4.886 $[4.59, 5.21]$ & 9.7 & 5.018 & 5.194 & 6.770 & 42.2 & 53.0 & 12.4 & 18.8 & 2.2 & 9.6 \\
    6 (6) & Claude 3 Opus & 4.595 $[4.31, 4.88]$ & 4.5 & 4.718 & 4.830 & 6.768 & 44.8 & 50.8 & \textbf{15.4} & 19.2 & 2.0 & 6.6 \\
    7 (7) & Gemini 1.5 Flash & 3.751 $[3.44, 4.04]$ & 16.5 & 3.824 & 4.330 & 5.122 & 55.4 & 62.8 & 9.2 & 12.0 & 3.4 & 9.6 \\
    8 (8) & Claude 3 Haiku & 3.540 $[3.23, 3.86]$ & 47.8 & 3.640 & 4.234 & 5.026 & 60.0 & 67.4 & 8.8 & 13.2 & 3.4 & 11.2 \\
    9 (9) & Llama 4 Maverick & 3.488 $[3.21, 3.79]$ & 39.7 & 3.582 & 4.046 & 5.200 & 61.4 & 68.6 & 12.4 & 15.4 & 4.8 & 10.6 \\
    10 (11) & GPT-4o & 2.069 $[1.86, 2.29]$ & 30.6 & 2.080 & 2.660 & 3.336 & 69.4 & 77.4 & 2.6 & 3.4 & 1.6 & 6.0 \\
    11 (10) & Llama 4 Scout & 1.996 $[1.78, 2.22]$ & 54.1 & 2.094 & 2.380 & 3.568 & 78.0 & 84.2 & 10.8 & 13.0 & 3.8 & 8.0 \\
    12 (13) & Gemini 2.5 Pro & 1.877 $[1.68, 2.08]$ & 67.0 & 1.932 & 1.982 & 3.618 & 80.0 & 86.4 & 7.8 & 10.2 & 2.8 & 6.4 \\
    13 (12) & o3 & 1.874 $[1.67, 2.08]$ & 69.2 & 1.962 & 1.970 & 3.636 & 81.2 & 88.0 & 11.6 & 14.0 & 4.2 & 8.6 \\
    14 (14) & Gemini 2.5 Flash & 1.839 $[1.63, 2.05]$ & 53.9 & 1.879 & 2.098 & 3.118 & 74.4 & 81.0 & 4.4 & 6.0 & 1.4 & 4.2 \\
    15 (15) & Llama 3 70B & 1.327 $[1.14, 1.53]$ & 29.2 & 1.337 & 1.680 & 1.816 & 81.2 & 84.6 & 1.2 & 1.4 & 1.2 & 3.6 \\
    16 (16) & o4-mini & 1.273 $[1.10, 1.45]$ & 34.2 & 1.311 & 1.290 & 2.418 & 85.6 & 90.2 & 4.6 & 6.4 & 2.4 & 5.2 \\
    17 (17) & o3-mini & 1.161 $[1.02, 1.31]$ & 13.2 & 1.168 & 1.210 & 2.308 & 85.0 & 91.2 & 3.2 & 3.6 & 1.2 & 4.6 \\
    18 (18) & GPT-4.1 & 1.056 $[0.92, 1.21]$ & 33.5 & 1.064 & 1.134 & 2.096 & 87.4 & 93.2 & 1.0 & 1.2 & 1.2 & 3.2 \\
    19 (19) & GPT-4.1 mini & 1.025 $[0.89, 1.16]$ & 29.4 & 1.040 & 1.088 & 2.230 & 89.0 & 94.6 & 1.4 & 2.4 & 1.2 & 3.0 \\
    20 (20) & Grok-3 & 0.804 $[0.67, 0.95]$ & 0.0 & 0.818 & 0.918 & 1.424 & 89.6 & 93.4 & 1.2 & 1.8 & 1.2 & 3.2 \\
    \midrule
    \multicolumn{2}{@{}l}{\textbf{All 10,000 MSB Rows (Exact)}} & \textbf{3.391} & - & \textbf{3.455} & \textbf{3.716} & \textbf{4.668} & \textbf{61.3} & \textbf{67.2} & \textbf{6.8} & \textbf{9.0} & \textbf{2.3} & \textbf{6.4} \\
    \bottomrule
  \end{tabular*}
  \par\smallskip\raggedright\tablefootnotefont{Bold marks top model mean per score column, peak GPT-4.1 $q \ge 2$ high-score disagreement rates ($\ge 15\%$), and bottom-row 10,000-item totals. Fixed-prior SSJA-RW attains its $4.985$ ceiling on 251 rows (473 exceed $4.967$) and reverses Haiku ($4.429$) below Sonnet 06/24 ($4.493$). On the 6,125 two-of-four consensus rows, valid Eq.~\eqref{eq:mode2} four-judge means satisfy $\mathrm{Ens4} \le 7.5$ structurally (0 rows $\ge 8$, sample max $6.5$, 0 rows $\ge 7$), SSJA-Gate caps 485 rows ($4.85\%$) in $(3.0, 6.5]$ ($\ge 3$: 558, $\ge 4$: 302, $\ge 5$: 140, $\ge 6$: 22, $\ge 7$: 0, $\ge 8$: 0). Joint paired contrast Haiku minus Sonnet (06/24): $+0.166$ $[-0.064, +0.385]$ ($\mathbb{P} = 91.6\%$), SSJA-Gate swaps Ranks 10/11 and 12/13 vs.\ Ens4 ($\rho = 0.997$).}
\end{table}

\clearpage
\renewcommand{\tablebodyfont}{\fontsize{7.9}{9.1}\selectfont}
\renewcommand{\arraystretch}{0.88}
\subsection*{\hypertarget{analysis:robustness_v2}{Sensitivity to sampling and scoring choices}}
Table~\ref{tab:robustness_v2} examines how the CollabSkill estimates change with task overlap, missing records and grading noise. The continuation varies the criteria for human agreement and the quorum for review in HumanAgencyBench.

\begin{table}[!htbp]
  \centering
  \caption{Sensitivity to task overlap, missing logs, grading noise, human agreement, majority rules and quorum settings. The two panels use the original benchmark scales.}
  \label{tab:robustness_v2}
  \tablebodyfont
  \setlength{\tabcolsep}{2.4pt}
  \begin{tabularx}{\linewidth}{@{}>{\raggedright\arraybackslash}p{4.25cm}>{\raggedright\arraybackslash}p{6.1cm}>{\raggedright\arraybackslash}X@{}}
    \toprule
    \textbf{Audit Dimension} & \textbf{Subgroup / Regime Tested} & \textbf{Estimates and available 95\% CIs} \\
    \midrule
    \multicolumn{3}{@{}l}{\textit{Panel A: CollabSkill Sensitivity, Missingness, Grid Selection, and Noise Perturbations}} \\
    3$\times$3 task overlap \& 2-way CI & Unique tasks: E 109, R 77, C 82 (158 total), overlaps E$\cap$R 47, E$\cap$C 43, R$\cap$C 43, all-3 23 & Seen-task Confirm ($n=59$): pad $+4.91$, frz.\ MA $+13.15$. Unseen-task Confirm ($n=59$, $n_{\mathrm{low}}=18$): pad $+1.89$, frz.\ MA $+8.65$, Oldham $-0.301$. Two-way worker$\times$task CIs ($n=118$): frz.\ MA $[+0.82, +20.74]$, Oldham $[-0.579, -0.016]$. Targets both within-task and unseen-task generalization. \\
    Missingness by worker/task \& MCAR / FE CIs & Full 375 (91w, 158t) and Confirm Reserve (28w, 82t) & Worker missingness is strongly clustered ($\chi^2$ $p < 10^{-4}$: 60w 0\%, 28w partial, 3w 100\%, median 0\%, IQR $[0,20]\%$), task missingness is homogeneous ($p = 0.513$: 109t 0\%, 38t partial, 11t 100\%). MCAR miss$-$pres diffs: Full ov $-2.49$ $[-9.84, +5.04]$, corr $-2.82$ $[-12.84, +7.17]$, Res.\ ov $-3.14$ $[-16.84, +9.87]$, corr $-1.08$ $[-17.41, +12.19]$. Cond.\ FE contrasts vs.\ Cowork (Res.): Cl $+0.92$ $[-3.86, +5.48]$, Cx $-5.25$ $[-11.32, +1.07]$, Mn $-0.04$ $[-4.65, +4.35]$, Gm $-0.15$ $[-5.57, +4.85]$ (Strict-362 Cx $-2.58$ $[-5.84, +0.71]$). \\
    H2-Z 4-variant estimands & Confirm Reserve ($n=38$, 23w: 11 neg., range $-44.62$ to $+35.99$, med.\ $+1.07$, LOO $+1.74$ to $+5.40$) & Sess-w restd $+6.32$ $[+4.03, +8.71]$, sess-w fixed $+6.32$ $[-2.38, +14.15]$, worker-eq restd $+3.23$ $[-1.29, +7.58]$, worker-eq fixed $+3.23$ $[-5.41, +11.55]$. \\
    Explore $(\tau, \gamma)$ grid & Loss: min $|\text{bias}|$ and MAE on $\mathcal{L}_{75}$ s.t.\ 0 severe masks and $L_C \le 3.5$ & $\tau{=}75$: $\gamma{=}5$ MAE $0.793$ ($-0.302$, $L_C{=}4.6$), $\mathbf{\gamma{=}10}$ MAE $1.101$ ($+0.006$, $L_C{=}3.1$, $G$: $1.166$, $L_C{=}2.5$), $\gamma{=}15$ MAE $1.462$ ($+0.367$, $L_C{=}2.6$). $\tau{=}70, \gamma{=}10$: MAE $1.796$ ($+0.701$). $\tau{=}80, \gamma{=}10$: MAE $0.670$ ($-0.425$, forfeits passing $75$ to $80$). \\
    Noise: $C$-only ($\sigma = 3$) & $n = 62$ ($C \in [65, 85]$), 500 draws, max jump [95\% CI] / flip \% [CI] & Hard-75: $12.76$ $[11.15, 14.53]$ / $11.40\%$ $[7.31, 15.90]$. SV(75,10): $9.44$ $[8.01, 11.03]$ / $4.51\%$ $[2.12, 7.22]$. $G$(75,10): $9.43$ $[7.90, 11.08]$ / $4.60\%$ $[2.18, 7.76]$. \\
    Noise: Indep.\ $(C,S)$ ($\sigma = 3$) & Same 62 sessions, 500 independent draws & Hard-75: $13.85$ $[12.38, 15.38]$ / $12.48\%$ $[8.11, 17.47]$. SV(75,10): $10.83$ $[9.66, 12.19]$ / $5.49\%$ $[2.86, 8.35]$. $G$(75,10): $11.04$ $[9.78, 12.46]$ / $5.70\%$ $[2.97, 8.94]$. \\
    Noise: Corr.\ $\rho = 0.5$ ($\sigma = 3$) & Same 62 sessions, 500 correlated draws & Hard-75: $14.45$ $[13.06, 15.90]$ / $12.74\%$ $[8.34, 17.67]$. SV(75,10): $11.99$ $[10.89, 13.27]$ / $6.08\%$ $[3.38, 9.01]$. $G$(75,10): $11.84$ $[10.68, 13.16]$ / $6.11\%$ $[3.27, 9.30]$. \\
    \bottomrule
  \end{tabularx}
\end{table}

\FloatBarrier
\smallskip
\begin{center}
\begin{minipage}{\linewidth}
\tablebodyfont
\textbf{Table~\ref{tab:robustness_v2}} (continued) \quad Sensitivity of the judge comparisons\par\smallskip
\centering
\setlength{\tabcolsep}{2.4pt}
  \begin{tabularx}{\linewidth}{@{}>{\raggedright\arraybackslash}p{4.25cm}>{\raggedright\arraybackslash}p{6.1cm}>{\raggedright\arraybackslash}X@{}}
    \toprule
    \textbf{Audit Dimension} & \textbf{Subgroup / Regime Tested} & \textbf{Estimates and available 95\% CIs} \\
    \midrule
    \multicolumn{3}{@{}l}{\textit{Panel B: HumanAgencyBench Unanimity, Confusion Matrices, Calibration, and Quorum-Gate Operating Grids}} \\
    Unanimous \& rater-rotated & MSB any-code ($n=49$), same-code ($n=45$), rotated ($n=88, 266$), Proc.\ ($n=20$) & Any-code: Ens4 $+1.693$ (A $-41.0$, B $-59.1$ pp). Same-code: $+1.774$ (A $-43.7$, B $-60.6$ pp). Rotated vs.\ held-out human: Ens4 $+0.682$, GPT-4.1 $+2.259$, other humans $-1.135$. Proc.\ unanimous: $-0.144$. \\
    MSB 4-judge majority rules ($n = 150$) & Weak code majority ($\ge 0.5$, 128/22), Rater-union majority ($\ge 0.5$, 134/16), Strict code majority ($> 0.5$, 112/38) & \textbf{GPT-4.1} TP/FN/FP/TN (Sens., FPR): weak 21/107/0/22 (.164, 0), union 21/113/0/16 (.157, 0), strict 21/91/0/38 (.188, 0). \textbf{Claude 4}: weak 42/86/5/17 (.328, .227), union 44/90/3/13 (.328, .188), strict 39/73/8/30 (.348, .211). \textbf{o3}: weak 61/67/8/14 (.477, .364), union 64/70/5/11 (.478, .312), strict 57/55/12/26 (.509, .316). \textbf{Gemini 2.5}: weak 81/47/7/15 (.633, .318), union 85/49/3/13 (.634, .188), strict 76/36/12/26 (.679, .316). \\
    Residual dep.\ and per-code calibration (OOS-540) & 32 domain-codes macro (MSB 6-code in parens): Brier($Z$) / LogLoss / ECE5 & Judge score-error pair $r$ mean $0.572$ ($0.486$ to $0.607$), cond.\ code-judge $r$ mean $0.359$, cross-code SSJA-RW $|r|$ mean $0.138$ (max $0.547$). Prior $.1627/.4866/.0608$, Undamped $.1262/.4322/.0921$, Eq.-Rel $.1200/.3910/.0713$, Eq.-Prob $.1251/.3954/.0905$ (Brier-$h$ $.0492$), SSJA-RW $.1196/.3887/.0729$ (MSB $.1482/.4950/.1196$), Rater-Prob $.1212/.3896/.0855$ (Brier-$h$ $.0502$), Stack $\mathbf{.1185/.3849}/.0759$ (MSB $\mathbf{.1317/.4139/.0905}$). \\
    Quorum-gate grid (OOS-540 MSB, $n=90$) & $q \in \{1..4\} \times \text{cap} \in \{2..5\}$ (A/B) and cost $c_{\mathrm{FN}}\text{FN} + \text{FP}$ & $q{=}2$: cap 2 $18/90$ ($20.0\%$, $88.9\%$ A/B, $50.0\%$ H3, $+1$ ovCap, MAE $1.951$), \textbf{cap 3} $8/90$ ($8.9\%$, $87.5\%$ A/B, $37.5\%$ H3, $0$ added ovCap, MAE $1.929$, cost $41/101/201$ at $c_{\mathrm{FN}}\in\{2,5,10\}$), cap 4 $2/90$ ($2.2\%$, $0\%$ H3), cap 5 $0/90$. $q{=}1$ cap 3: $26/90$ ($28.9\%$, $88.5\%$ A/B, $53.8\%$ H3, $+1$ ovCap, MAE $1.814$, min cost $20/47/92$). $q{=}3$ cap 3: $3/90$ ($3.3\%$, $66.7\%$ A/B, $0$ ovCap). $q{=}4$: $0/90$. \\
    Primary partition (+ Code C) & Adding MSB Code C ($-4$) on human OOS-540 ($n=90$), $n=150$, and 10k rows & Human $n{=}150$: Gemini primary $\delta$ $+2.13 \to -0.35$ (Ens4 $+3.35$). OOS-540 $q{=}2$ cap 3 under A/B/C: $29/90$ ($32.2\%$) capped, $93.1\%$ A/B/C prec., $65.5\%$ H3 prec., $+1$ added ovCap, MAE $1.664$. 10k rows: $q{=}2$ triggers $6{,}125 \to 7{,}294$, caps $485 \to 1{,}411$, Ens4 $\ge 7$: $0 \to 128$. \\
    \bottomrule
  \end{tabularx}
  \par\smallskip\raggedright\tablefootnotefont{Bold marks selected operating points ($\gamma = 10$, quorum cap $3.0$) and lowest per-code Brier/LogLoss calibration scores.}
\end{minipage}
\end{center}
\FloatBarrier
\end{landscape}

\end{document}